\pdfoutput=1
\documentclass[10pt,twocolumn,letterpaper]{article}

\usepackage[pagenumbers]{cvpr}
\usepackage{mathtools}
\usepackage{multirow}
\usepackage{algorithm}
\usepackage{algorithmic}
\newcommand{\ours}{\texorpdfstring{S$^2$-JEPA}{S2-JEPA}\xspace}

\definecolor{cvprblue}{rgb}{0.21,0.49,0.74}
\usepackage[pagebackref,breaklinks,colorlinks,allcolors=cvprblue]{hyperref}

\title{\ours: Self-Indexed Slots for Reconstruction-Free Structured World Models}

\author{%
  Zeqiang Zhang$^{1}$, \ Zhao Yang$^{2, \dagger}$, \ Julian Zeitler$^{1}$, \ Fabian Wurzberger$^{1}$, \ Maximilian Otte$^{1}$ \\ Xinrui Zu$^{2}$, \ Jacob Eeuwe Kooi$^{2}$, \ Lincen Yang$^{3}$, \ Shujian Yu$^{2}$, \ Daniel Alexander Braun$^{1}$ \\
    \rule{0pt}{14pt}$^{1}$Universit\"at Ulm, Institut f\"ur Neuroinformatik\\
    $^{2}$Vrije Universiteit Amsterdam\quad $^{3}$Leiden University\\
    \texttt{yangzhaooba@gmail.com}\\
  \texttt{\{zeqiang.zhang, daniel.braun\}@uni-ulm.de}\\
  \small{$^{\dagger}$Corresponding author}
}

\begin{document}
\addtocontents{toc}{\protect\setcounter{tocdepth}{-1}}
\maketitle
\begin{abstract}
Joint-embedding predictive architectures (JEPAs) enable effective model-predictive control in latent space without decoders, rewards, or pixel reconstruction. However, standard single-vector embeddings compress visual scenes into monolithic representations, exposing no internal spatial structure or object-level correspondence. Existing structured alternatives address this limitation by relying on pixel decoders, explicit temporal trackers, or heavy pretrained foundation models.
In this work, we demonstrate that persistent slot identity can emerge purely from an ordered slot architecture coupled with a non-contrastive predictive objective, where slot index $n$ binds to the same physical entity across independently encoded frames without requiring any auxiliary machinery.
We introduce \ours, an end-to-end, reconstruction-free world model that represents each frame as an ordered set of keypoint slots.
Trained strictly from scratch without decoders or pretrained features, \ours matches its single-vector baseline (LeWM) across standard benchmarks with fewer parameters and faster planning speed. Furthermore, this keypoint formulation resolves single-vector failure modes on multi-object environments and achieves remarkable visual robustness under out-of-distribution goal recoloring, offering an efficient and structurally interpretable path for latent-space planning.
\end{abstract}
\section{Introduction}
\label{sec:intro}

\begin{figure}[t]
  \centering
  \includegraphics[width=\linewidth]{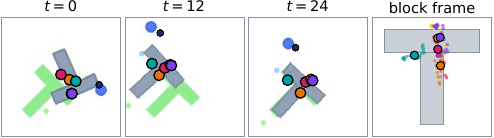}
  \caption{\textbf{Slot identity is learned and the same slot is the same thing in every frame.} \ours encodes every frame on its own into sixteen keypoint slots. On this PushT clip each slot keeps its place. Large markers: the five slots anchored to the block, in fixed colors (two coincide); small: slots on the pusher. Right: the block slots in the block's own frame over all 25 frames; each stays within 4--7\,px of one spot.}
  \label{fig:film}
\end{figure}

Latent world models plan by imagining the future in a learned embedding and comparing it with an embedded goal.  Recent joint-embedding predictive architectures (JEPAs) have achieved competitive model-predictive control (MPC) only by an encoder and a predictor trained from pixels with a prediction loss and a distributional regularizer, with no decoder, no reward and no pretrained features~\citep{lecun2022path,balestriero2025lejepa,maes2026leworldmodel}. However, they compress the whole image into one vector where color, texture and geometry are entangled. This global embedding prevents the planner from measuring spatial relations directly: it cannot measure the distance to an individual object, weigh specific components, or align local parts between an imagined rollout and a goal image.

Structured latents address this issue by decomposing scenes into keypoint slots which require both localization (where entities are) and persistent identity (which slot corresponds to which entity across frames and goals). Prior object-centric models obtain these properties through external mechanisms: pixel reconstruction forces slots to cover visual content \citep{greff2019multi,daniel2022unsupervised}, while specialized tracking modules~\citep{daniel2023ddlp}, fixed proposal anchors~\citep{daniel2026latent} or previous-frame initialization~\citep{wu2022slotformer} enforce temporal consistency across frames.

In this paper, we show that slot identity can instead emerge purely from an ordered slot architecture coupled with a predictive objective (Fig~\ref{fig:film}). We introduce \textbf{\ours}, an entirely reconstruction-free, keypoint-based world model. We replace the single latent vector with an ordered set of keypoint slots, each a position with a small appearance feature. The principle is to treat the set as ordered everywhere. The prediction loss compares predicted slot $n$ with encoded slot $n$ of the next frame with no matching step, so keeping each slot on the same content becomes the cheapest solution. To prevent index consistency from collapsing into trivial solutions, we introduce Stacked SIGReg, which regularizes the entire ordered set as a single sample, avoiding having slots park on static backgrounds or collapse onto a single point. Because slot identity is consistent across independently encoded frames, planner needs only a per-slot distance between the imagined future and the goal, with no decoder, tracker or matching at any stage.

\begin{figure}[t]
  \centering
  \includegraphics[width=\linewidth]{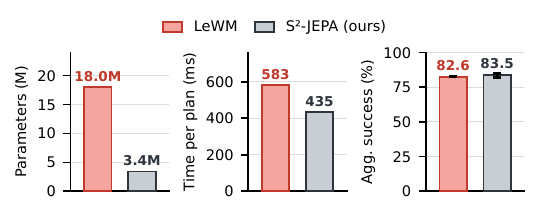}
  \caption{\textbf{\ours matches LeWorldModel at much fewer parameters with faster planning speed.} Left: total parameter count. Middle: time per plan. Right: aggregate goal-conditioned planning success on the four LeWM benchmark tasks.}
  \label{fig:fig1}
\end{figure}

Our contributions are:
\begin{itemize}
  \item \textbf{Entity binding without decoders or trackers.} Pairing an ordered prediction loss with Stacked SIGReg binds each slot index of a per-frame encoder to a persistent physical entity. This identity forms directly in the representation across both simulation and real robot video, requiring no decoders, trackers, or planning supervision (\cref{sec:identity,sec:real}).
  \item \textbf{Structured latent space for efficient planning.} With several small moving objects, \ours binds every object, predicts its bounces and collisions, and plans where single-vector models trained from scratch fall behind (\cref{sec:balls}). On the LeWM benchmark it matches LeWM with five times fewer parameters and faster planning (\cref{sec:bench}).
  \item \textbf{Appearance-invariant planning via slot indices.} Scoring rollouts by comparing slot $n$ with goal slot $n$ makes planning indifferent to a recolored goal. Ablations confirm that the planner relies directly on this index alignment: matching-based metrics lose success and scrambling the indices destroys it (\cref{sec:bench,sec:identity}).
\end{itemize}

\section{Preliminaries}
\label{sec:prelim}
\paragraph{Problem Setting.}
We consider goal-conditioned MPC tasks from offline, reward-free trajectories $\tau = (o_1, a_1, \allowbreak o_2, a_2, \dots, o_T)$, where $o_t$ denotes an RGB frame and $a_t$ the action at step $t$. Given the current observation $o_t$ and a target goal image $o^g$, the objective is to sequence actions such that the environment reaches the goal state. Latent world models~\citep{zhou2024dino,maes2026leworldmodel} tackle this by learning an image encoder $f_\theta$ and a latent dynamics predictor $T_\psi$, enabling planning entirely within the learned representation space.

\paragraph{LeWorldModel.}
LeWM~\citep{maes2026leworldmodel} builds upon JEPA by mapping each observation to a global vector $z_t = f_\theta(o_t) \in \mathbb{R}^D$ using a ViT encoder. A Transformer-based dynamics model $T_\psi$ predicts the future embedding $\hat{z}_{t+1}$ from a temporal context of recent embeddings and actions $T_\psi(z_{t-2:t}, a_t)$. The encoder $f_\theta$ and predictor $T_\psi$ are trained end-to-end directly from pixels via:
\begin{equation}
  \mathcal{L}_{\text{LeWM}} = \big\|\hat{z}_{t+1}- z_{t+1}\big\|^2 + \lambda\,\mathrm{SIGReg}\big(\{z^{(b)}\}_{b=1}^{B}\big).
  \label{eq:lewm}
\end{equation}
where $B$ is the batch size. The first term optimizes one-step predictive accuracy. To prevent the trivial constant-representation collapse, LeWM incorporates SIGReg~\citep{balestriero2025lejepa}. SIGReg treats the batch embeddings $\{z^{(b)}\}_{b=1}^B$ as empirical samples, projects them along random 1D directions, and penalizes deviations from a standard normal distribution $\mathcal{N}(0, I_D)$ to encourage an isotropic Gaussian coverage.

\paragraph{Latent Planning.}
Candidate action sequences are rolled out through $T_\psi$ from $z_t=f_\theta(o_t)$ for $H$ steps and scored by a distance $d(\hat z_{t+H}, z^g)$ to the encoded goal $z^g=f_\theta(o^g)$, usually the squared Euclidean distance. The Cross-Entropy Method (CEM)~\citep{rubinstein2004cross} minimizes this cost by repeatedly refitting a Gaussian over action sequences to the lowest-cost samples, and the plan is executed in a receding-horizon fashion.

\section{Method: \ours}

\begin{figure*}[t]
  \centering
  \includegraphics[width=0.78\linewidth]{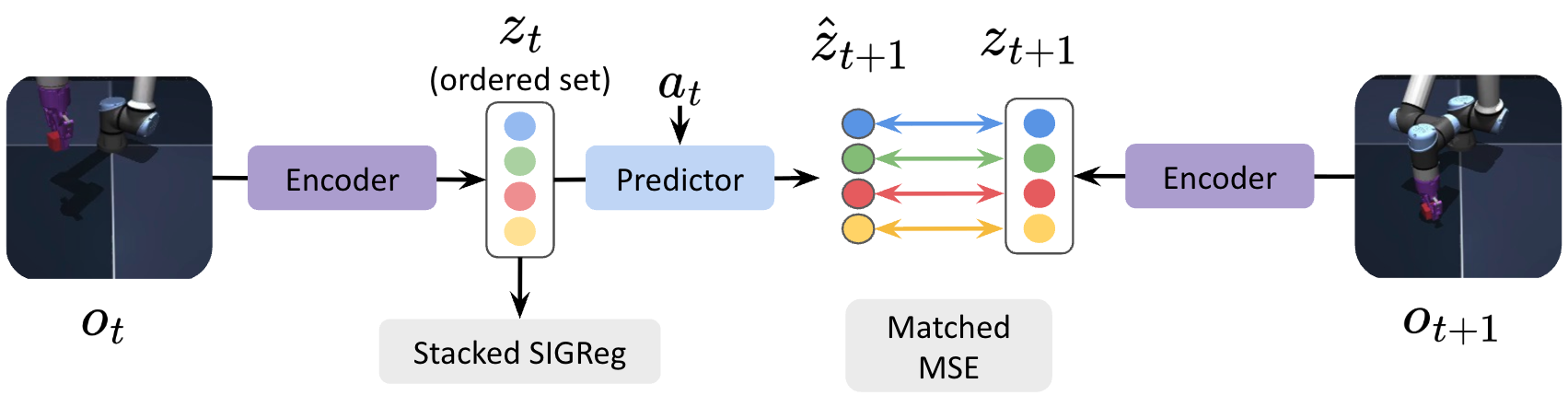}
\caption{\textbf{Overview of the \ours framework.} Each frame is encoded independently into an ordered set of $N{=}16$ keypoint slots (colors indicate slot indices). A relational predictor consumes recent slot tokens along with action $a_t$ to forecast the next latent set $\hat{z}_{t+1}$. Slot identity emerges from two objectives: an \emph{ordered prediction loss} that compares predicted and encoded slots strictly index-for-index without matching (colored arrows), and \emph{Stacked SIGReg}, which regularizes each frame's concatenated slot set toward an isotropic Gaussian across the batch. See \cref{app:algo} for details.}
  \label{fig:pipeline}
\end{figure*}

\ours modifies the LeWM pipeline (\cref{sec:prelim}) around a single principle: treating structured slot sets as ordered vectors instead of permutation-invariant collections. \cref{fig:pipeline} illustrates the architecture and self-indexed training pipeline of \ours.

\subsection{Keypoint Slot Encoder}
\label{sec:encoder}
The latent state consists of $N$ structured slots. Each slot combines a two-dimensional spatial keypoint with a local visual descriptor:
\begin{equation}
z = f_\theta(o) = \{(p_n, f_n)\}_{n=1}^{N},
\end{equation}
where $p_n \in [-1,1]^2$ indicates the position and $f_n \in \mathbb{R}^d$ illustrates the corresponding feature.

\begin{figure}[t]
  \centering
  \includegraphics[width=\linewidth]{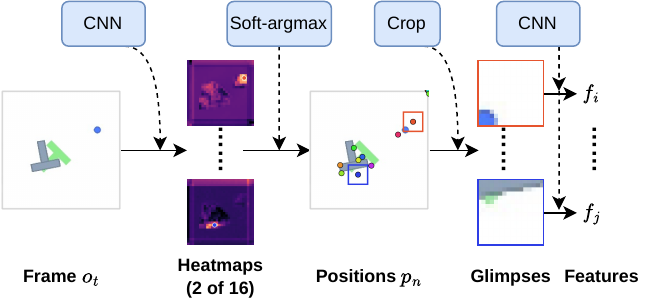}
  \caption{\textbf{Keypoint Slot Encoder.} A convolutional backbone produces one heatmap per slot; the spatial soft-argmax of heatmap $n$ is the position $p_n$, and a $36$-pixel glimpse cropped at $p_n$ is encoded by a shared CNN into the feature $f_n$. Two of the sixteen slots are followed through the panels: one on the pusher, one on the block.}
  \label{fig:encoder}
\end{figure}

\paragraph{Position.}
As shown in \cref{fig:encoder}, a convolutional backbone maps the input image to a $28{\times}28$ feature grid. To select keypoints by feature direction, cell features are $L_2$-normalized, scaled by $\sqrt{C}$, and projected to $N$ spatial heatmaps $H_n$. The 2D position $p_n \in [-1,1]^2$ of slot $n$ is computed via a spatial soft-argmax:
\begin{equation}
  p_n = \sum_{u,v} \mathrm{softmax}_{uv}\big(H_n + B_n\big) \cdot g_{uv},
  \label{eq:softargmax}
\end{equation}
where $g_{uv} \in [-1,1]^2$ are normalized grid cell coordinates and $B_n$ is a learned bias map initialized along a golden-angle spiral~\citep{VOGEL1979179} to break spatial symmetry. This formulation provides a continuous, differentiable expectation over keypoint coordinates across frames.

\paragraph{Glimpse features.} The local visual feature is extracted by cropping a patch around the predicted keypoint, $f_n = g_\phi(\Gamma(o, p_n))$, where $\Gamma$ extracts a window centered at $p_n$ and $g_\phi$ is a shared convolutional projection network. Each slot therefore sees only its own neighbourhood; whatever global state the planner needs must be expressed by where the slots are.

\subsection{Relational Slot Predictor}
\label{sec:predictor}

The dynamics model $T_\psi$ is a transformer over slot tokens. Token $n$ concatenates the features of slot $n$ from the two most recent frames, its current position, and its frame-to-frame displacement:
\begin{equation}
  u_n = W\,[\,f_{t,n};\ f_{t-1,n};\ p_{t,n};\ p_{t,n}-p_{t-1,n}\,],
  \label{eq:token}
\end{equation}
directly exposing each slot's velocity to the predictor. The action $a_t$ is appended as an additional token. Within head $h$, the attention logit between slots $i$ and $j$ is biased by a learned function $b^h$ of their relative displacement:
\begin{equation}
  \alpha^{h}_{ij} = \frac{q_i^{h\top} k_j^{h}}{\sqrt{d}} + b^{h}(p_{t,j}-p_{t,i}),
  \label{eq:relbias}
\end{equation}
conditioning pairwise slot interactions on their relative spatial geometry. The network outputs residual updates for each slot, $\hat p_{t+1,n} = p_{t,n} + \Delta p_n$ and $\hat f_{t+1,n} = f_{t,n} + \Delta f_n$, via two zero-initialized linear heads. Therefore, the model defaults to predicting a static scene at initialization and learns dynamic deviations from it. The predictor is rolled out autoregressively,
\begin{equation}
  \begin{aligned}
  \hat z_{t+1} &= T_\psi(z_{t-1}, z_t, a_t),\\
  \hat z_{t+k} &= T_\psi(\hat z_{t+k-2}, \hat z_{t+k-1}, a_{t+k-1}),
  \end{aligned}
  \label{eq:rollout}
\end{equation}
over $K$ steps for the training objective (\cref{sec:objective}) and across the planning horizon at test time.

Crucially, the architecture fixes how slot $n$ is computed, comprising a position and a feature, while leaving what a slot refers to unconstrained. The predictor treats all slots uniformly with no per-slot embeddings, and each frame is encoded independently without a spatial tracker. Therefore, whether slot $n$ follows the same entity across frames is decided by the training objective.

\subsection{Index-Aligned Training Objective}
\label{sec:objective}

The objective keeps the two terms of \cref{eq:lewm} (a prediction loss and SIGReg) but changes how each of them treats the set of slots: the loss compares slots index for index, and SIGReg sees the whole ordered set as one sample.

\paragraph{Ordered prediction.}
The dynamics model is trained with an open-loop latent prediction error over a horizon of $K$ steps by index-matched prediction loss:
\begin{equation}
\mathcal{L}_{\text{pred}} = \sum_{k=1}^{K} \big\| \hat z_{t+k} - z_{t+k} \big\|^2, \qquad K = 3.
\label{eq:pred}
\end{equation}
In this formulation, predicted slot $n$ is penalized directly against encoded slot $n$ at the target timestep. Because physical dynamics are continuous and predictable, an encoder that swaps entity assignments across frames incurs large prediction penalties. The minimal-loss solution for the network is therefore to bind each slot index to a consistent, temporally coherent visual structure, particularly controllable entities whose motions correlate with input actions.

\paragraph{Stacked SIGReg.}
An index can be consistent without meaning anything: parking every slot on static background, or piling all slots onto one easily predicted point, both satisfy \cref{eq:pred} perfectly. To prevent these collapses, we apply SIGReg to the ordered set of one frame as a single sample, once for the positions, $P=[p_1;\dots;p_N]$, and once for the features, $F=[f_1;\dots;f_N]$,
\begin{equation}
  \resizebox{0.905\linewidth}{!}{$
  \mathcal{L}_{\text{Stacked SIGReg}} = \lambda_p\,\mathrm{SIGReg}(P/\sigma_p) + \lambda_f\,\mathrm{SIGReg}(F),$}
  \label{eq:stacked}
\end{equation}
where $\lambda_p$ and $\lambda_f$ weight the two terms and $\sigma_p$ is a position scale. Unit variance for positions would push every slot to the image border; dividing by $\sigma_p$ makes the target a Gaussian of standard deviation $\sigma_p$ centred on the image. Because this penalty acts on the joint set across the batch, a parked slot has zero variance and piled-up slots are perfectly correlated; both are far from Gaussian and are pushed away.

In practice, the regularizer and the prediction loss settle into a balance. If a slot moves randomly to satisfy the regularizer, the predictor cannot guess its next position and gets a high prediction error. In a fixed scene, the only predictable change is the motion of real objects. Because object motion is much simpler than the full set of slots, the stacked set never spreads out equally in all directions: active slots attach to moving objects, sometimes placing several slots on the same rigid body (\cref{fig:film}), while spare slots rest on the static background (\cref{fig:balls_film}). Finally, because Stacked SIGReg measures change across the batch, datasets with many different scenes already provide enough change on their own, giving the slots no reason to move (\cref{app:real}). We test different values of $\lambda_p$, $\lambda_f$, and $\sigma_p$ in \cref{app:sensitivity}.

\paragraph{Overall objective.}
Stacking rules out the degenerate joints and the ordered loss decides what the non-degenerate solution tracks. Combining both terms, the training objective of \ours is $\mathcal{L} = \mathcal{L}_{\text{pred}}+ \mathcal{L}_{\text{Stacked SIGReg}}$.

\subsection{Slot-Matched Planning Cost}
\label{sec:plan}

Because slot indices consistently reference the same visual components across independently encoded observations, an encoded goal image $z^g = f_\theta(o^g)$ provides pre-aligned target coordinates. Model-predictive control therefore evaluates candidate trajectories by comparing predicted and goal slot positions at identical indices:
\begin{equation}
    C(\hat z_{t+K}, z^g) = \frac{1}{N} \sum_{n=1}^{N} \big\| \hat p_n^{t+K} - p^g_n \big\|_2.
\end{equation}
Notably, appearance features $f_n$ are excluded from this objective; by optimizing purely in keypoint coordinate space, the planner gains natural invariance to visual shifts such as recoloring. We analyze the inclusion of appearance features in the planning cost in \cref{app:feature_cost}.

\section{Experiments}
\label{sec:experiments}

We begin with scenes of several moving objects, where single vectors cannot separate the parts (\cref{sec:balls}), and then turn to the LeWM benchmark, including goals whose appearance changes (\cref{sec:bench}). \Cref{sec:identity} takes the model apart to see where identity comes from and how the planner uses it, and \cref{sec:real} applies the recipe to real robot video.

\paragraph{Baselines and implementation setup.}
\label{sec:setup}
To evaluate these questions under a controlled setting, we focus our main comparisons on decoder-free JEPA world models that directly support latent-distance MPC without auxiliary matching.
Specifically, we compare \ours against four baselines representing distinct JEPA architectural paradigms, all using an identical CEM planner: \textbf{LeWM}~\citep{maes2026leworldmodel}, a single-vector JEPA baseline from which our model derives; \textbf{Delta-JEPA}~\citep{zhang2026deltajepa}, a single-vector model trained from scratch that prevents collapse by decoding actions from latent frame differences; \textbf{DINO-WM}~\citep{zhou2024dino}, which plans over frozen pretrained features; and \textbf{C-JEPA}~\citep{nam2026causal}, an object-centric model combining pretrained slot extraction with object-level latent masking. Particle world models~\citep{daniel2023ddlp,daniel2026latent} learn keypoint particles through pixel reconstruction and act through learned policies or set matching; we compare with them in \cref{app:particle}.

 All baselines share identical planner budgets, goal metrics, start-goal pairs, and evaluation episodes, differing solely in their latent representations and cost functions. We report mean results across random seeds (see \cref{app:experiment} for experimental details and \cref{results} for comprehensive results).

\subsection{Identity, Prediction and Planning on Balls2D}
\label{sec:balls}

Balls2D is a controlled environment built around three properties: several small objects that move independently, a number of objects we can set, and ground-truth positions that are used only for evaluation. The discs either move freely and bounce off the walls and off each other (\emph{bounce}), or are pushed by an agent disc towards their positions in a goal image (\emph{push}). The two modes ask whether a latent predicts the motion of several objects, and whether it supports planning for them. Every model is trained from scratch on 500 scripted episodes per setting; the frozen DINOv2 encoder of DINO-WM and C-JEPA is the only pretrained component.

\paragraph{Results.}
\begin{figure}[t]
  \centering
  \includegraphics[width=\linewidth]{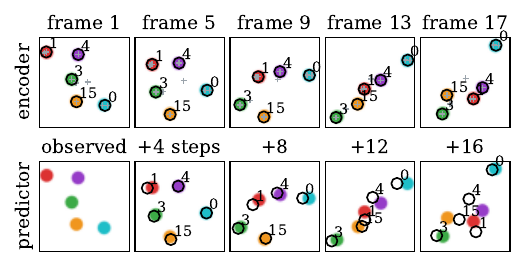}
  \caption{\textbf{Identity and prediction.} Balls2D with five large discs that bounce off the walls and off each other. \textbf{Top:} circles are the slots that bind a disc. The same index sits on the same disc in every frame. \textbf{Bottom:} the same frames predicted by the predictor, rolled out open-loop from frames 0 and 1 with no further input. The rollout follows the discs through the bounces and collisions.}
  \label{fig:balls_film}
\end{figure}
\begin{figure}[t]
  \centering
  \includegraphics[width=\linewidth]{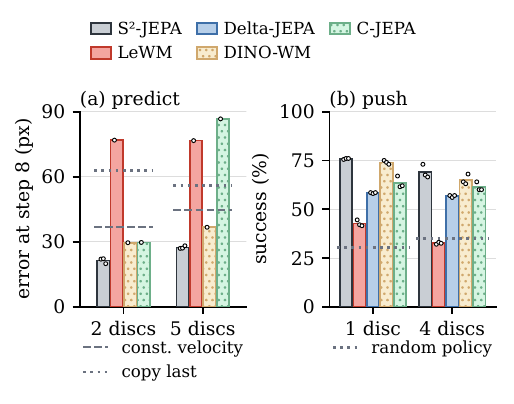}
  \caption{\textbf{Results for Balls2D prediction and planning} across object counts (every count and rollout step in \cref{app:balls2d}). DINO-WM and C-JEPA (dotted) build on frozen pretrained DINOv2 features, whereas the others are trained from scratch. \textbf{(a)} Free motion (2 and 5 discs): each model is rolled out from two observed frames without actions, and read-out disc positions are compared against ground truth 8 steps (16 frames) ahead (lower is better; Delta-JEPA does not apply to action-free motion). \textbf{(b)} Push (1 and 4 discs): an agent disc must push the target discs to goal image positions 15 steps ahead; success requires every disc within 16 pixels after 50 steps.}
  \label{fig:balls}
\end{figure}

After ten epochs of training, the objective cleanly separates the scene (\cref{fig:balls_film}, top): each moving disc claims its own slot and holds onto it through bounces and collisions, even though every frame is encoded on its own, while the remaining slots settle on the background. Quantitative identity scoring (\cref{sec:identity}) confirms that every disc is tracked without fail, reaching $R^2{=}1.00$ across 2, 4, and 5 discs. Because slot indices stay consistent over time, the predictor can roll the scene forward as distinct physical entities (\cref{fig:balls_film}, bottom). Eight steps ahead, \ours places the discs more accurately than every baseline and beats constant-velocity extrapolation (\cref{fig:balls}a), showing that the dynamics model actually learns wall bounces and collisions.

\begin{figure}[t]
  \centering
  \includegraphics[width=\linewidth]{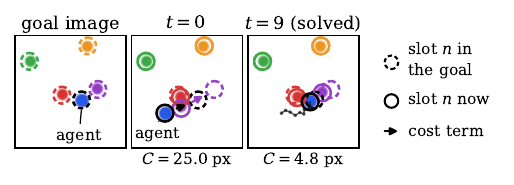}
  \caption{\textbf{Planning with the index-matched cost.} A push episode with four target discs and a larger blue agent disc. \textbf{Left:} the goal image encoded on its own, with dashed rings marking the slot on each disc. \textbf{Middle:} the initial state (solid rings), where arrows connect mismatched slots of the same index $n$ to form the planning cost $C$. Since only the purple disc is far from its goal, the cost directs the agent straight toward it. \textbf{Right:} the solved state, showing the agent's path after pushing the purple disc into place.}
  \label{fig:balls_plan}
\end{figure}

This reliable tracking translates directly into control (\cref{fig:balls}b). LeWM's single vector fails to retain the positions of multiple objects, leaving its push success near a random policy. Delta-JEPA improves on that floor, yet \ours stays ahead of both at every disc count. Meanwhile, the two models built on frozen DINOv2 features hold the discs only in part: DINO-WM's patch grid requires a post-hoc probe and drifts as the rollout lengthens, while C-JEPA's slots lose track once there are more than two discs. Without any pretraining, \ours matches DINO-WM in planning success and leads C-JEPA, while running faster at test time. \Cref{fig:balls_plan} shows how this works in practice: because the goal image is simply another frame encoded on its own, its slot $n$ sits on the same disc as slot $n$ in the current frame, allowing the planning cost to guide the agent straight toward whichever disc is out of place.

\subsection{Planning on the Benchmark}
\label{sec:bench}
\begin{figure}[ht]
  \centering
  \includegraphics[width=\linewidth]{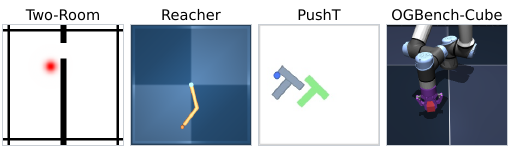}
  \caption{\textbf{The four tasks} of the LeWM benchmark.}
  \label{fig:envs}
\end{figure}

\begin{figure*}[t]
  \centering
  \includegraphics[width=\linewidth]{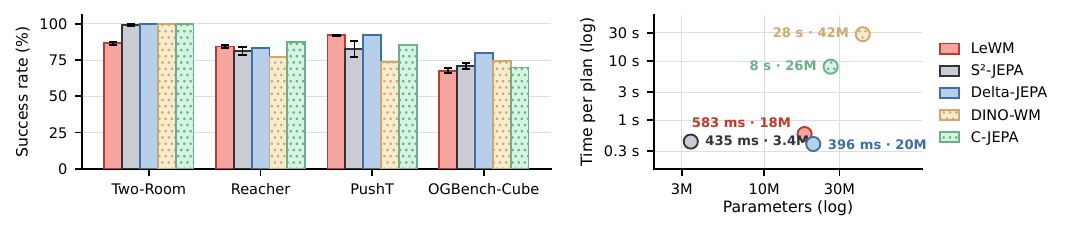}
  \caption{\textbf{\ours is on par with baseline models on standard benchmark with less parameters.} Left: planning success on the four LeWM benchmark tasks and paired episodes (Delta-JEPA and DINO-WM are the released checkpoints, DINO-WM evaluated on 200 episodes; C-JEPA is the released checkpoint on PushT and trained by us on the other tasks; dotted bars and markers mark the two models built on frozen pretrained DINOv2 features). Right: planning time per CEM solve against parameter count (both log scale), measured back to back on one H100 node (median of three repeats).}
  \label{fig:planning}
  \vspace{-10pt}
\end{figure*}
We next evaluate \ours on standard LeWM benchmarks (\cref{fig:envs}): Two-Room (navigation through a doorway), Reacher (DeepMind Control, two-link arm), PushT (pushing a T-block to a fixed goal pose), OGBench Cube (a 3-D arm relocating a cube).

\paragraph{Matching Performance with Fewer Parameters.}

Across standard tasks, \ours achieves an overall success rate comparable to baselines (\cref{fig:planning}). Among the models trained from scratch, Delta-JEPA has the highest mean success, and \ours matches LeWM with a fifth of the parameters and a shorter planning time (\cref{fig:planning}); the models built on pretrained features reach similar success at many times the planning time. This is because introducing slots simplifies model predictive planning. By routing predictions through a concise set of object slots via a lightweight relational network, \ours significantly reduces both model size and computational latency per planning solve.

The underlying task-level trade-offs reveal a clear pattern: our model excels when goals are explicitly positional, but experiences minor degradation when goals require complex multi-joint arm configurations or fine-grained contact dynamics. On PushT, the orientation is held mostly in the glimpse features (\cref{sec:identity}), which the position cost does not read. Adding a feature term to the cost recovers part of this success (\cref{app:feature_cost}).

\paragraph{Planning with recolored goal.}
\label{sec:discussion}
\begin{figure}[t]
  \centering
  \includegraphics[width=\linewidth]{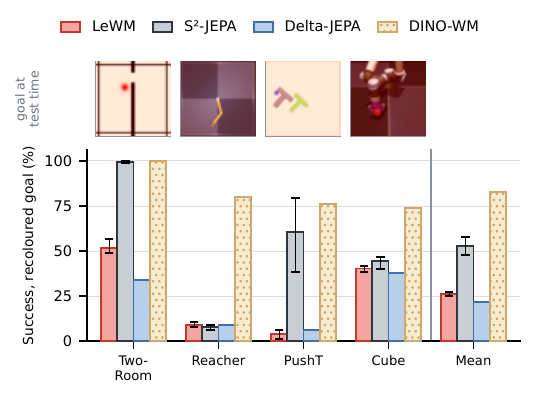}
  \caption{\textbf{Evaluation under unseen goal recoloring.} Top: Test-time goal images with out-of-distribution color shifts. Bottom: Planning success rates across four benchmarks (200 episodes/seed). \ours preserves strong robustness without pretraining, significantly closing the gap to frozen-feature DINO-WM (dotted line).}
  \label{fig:robust}
\end{figure}

A cost that reads only slot positions should not care how the goal looks. We recolor the goal image at test time with colors never seen in training (\cref{fig:robust}). The single vectors trained from scratch lose most of their success, because a recolored goal vector resembles no state they can reach. \ours keeps Two-Room almost intact and most of PushT, where the keypoints survive the recoloring. On Reacher's thin arm the keypoints move with the color, and every model trained from scratch fails. DINO-WM, whose features are pretrained on large image collections, is the most robust. \citet{nazirjonov2026better} observe the same collapse of LeWM under object-level appearance shifts and attribute the robustness of slot and patch models largely to pretrained features; \ours obtains much of this robustness without them. We further evaluate \ours under partial object occlusion in \cref{app:occlusion}, where slot identity also remains stable under moderate disturbances.

\subsection{Mechanistic Analysis and Ablation Studies}
\label{sec:identity}

We now take the model apart to check what each slot encodes, which ingredients create slot identity, and whether the planner relies on the index. Since slot positions are explicit image coordinates, slot identity can be evaluated directly from the encoder without a planner or decoder. For each ground-truth entity we encode 720 frames independently, fit an affine map from the entity's position to each slot's position, and take the best slot's $R^2$ among slots that move at least half as far as the entity. Using this identity metric, dedicated slots show strong spontaneous alignment to task-relevant entities ($R^2{=}0.99$ for the agent, $0.87$ for the block on PushT; \cref{fig:film}).

\begin{table}[t]
  \centering
  \setlength{\tabcolsep}{5pt}
  \resizebox{\linewidth}{!}{
  \begin{tabular}{@{}lcc@{}}
    \toprule
    \textbf{PushT, $N{=}16$} & \textbf{Success (\%)} & \textbf{Agent / block ($R^2$)} \\
    \midrule
    \textbf{Full recipe} & \textbf{82.6} & 0.99 / 0.87 \\
    \midrule
    \multicolumn{3}{@{}l}{\textit{Training, same encoder}} \\
    SIGReg $\to$ pooled & 13.3 & 0.51 / 0.85 \\
    SIGReg $\to$ none & 3.2 & -- / -- \\
    Pred.\ loss $\to$ Chamfer & 7.2 & 0.47 / 0.37 \\
    Predictor $\to$ MLP & 48.4 & 1.00 / 0.62 \\
    \midrule
    \multicolumn{3}{@{}l}{\textit{Format}} \\
    Bias maps $B_n$ $\to$ none & 83.9 & 0.99 / 0.88 \\
    Encoder $\to$ slot attention & 72.7 & 0.24 / 0.13 \\
    Latent $\to$ one pooled vector & 55.9 & -- \\
    LeWM shrunk to 3.8M & 24.5 & -- \\
    \midrule
    \multicolumn{3}{@{}l}{\textit{Planning cost on the full recipe}} \\
    Cost $\to$ Chamfer & 63.2 & \\
    Cost $\to$ Hungarian & 72.8 & \\
    Goal indices permuted & 7.5 & \\
    \bottomrule
  \end{tabular}}
  \caption{\textbf{Ablation analysis on PushT} (success in \% over 500 paired episodes per seed, mean of three seeds). Agent / block: median over seeds of the best-slot $R^2$; --: no slot moves, or no slots. Training ablations keep the encoder and change one ingredient; format controls change the encoder or the latent; the last block changes only the planning cost of the full model.}
  \label{tab:ablation}
  \vspace{-5pt}
\end{table}

\paragraph{The objective decides what each slot tracks.}
Each training ablation in \cref{tab:ablation} changes one ingredient while keeping the encoder, along with its per-slot heatmaps and bias maps, and each produces a distinct failure mode. With SIGReg applied to slots pooled as separate samples, the slots move together and none tracks the agent cleanly. Without SIGReg, every slot freezes. With a permutation-invariant Chamfer prediction loss, the slots keep moving but track neither the agent nor the block, and planning collapses. Therefore, the ordered loss makes each index follow an entity across frames, while the stacked regularizer prevents the slots from freezing or collapsing together. Ablating the bias maps $B_n$ does not affect planning or slot identity, showing that the training objective alone could govern entity binding.

\paragraph{The predictor and the format.}
A per-slot MLP predictor, which forecasts each slot without seeing the others, binds the agent in every seed but the block in only one, and loses two fifths of the planning success. The block moves only when the agent pushes it, and binding a passive object requires a predictor that models cross-slot interactions. A slot-attention encoder trained with the same objective still plans, but no slot follows the agent or the block ($R^2{=}0.24 / 0.13$); its identity lives in feature space, where the position cost has little to read. On PushT, the slot structure is also what enables effective planning at this small scale. Applying the same objective to a single vector pooled from the same CNN falls well behind, and LeWM shrunk to 3.8M parameters fails.

\paragraph{The planner uses the index.}
Planning cost ablations confirm that the planner explicitly exploits this learned slot alignment. On the full model, replacing the index-matched cost with permutation-invariant matching (Hungarian or Chamfer) over the same positions lowers success, and permuting the goal's slot indices destroys it. The planner relies directly on slot $n$ of the rollout matching slot $n$ of the goal.

\begin{figure}[t]
  \centering
  \includegraphics[width=\linewidth]{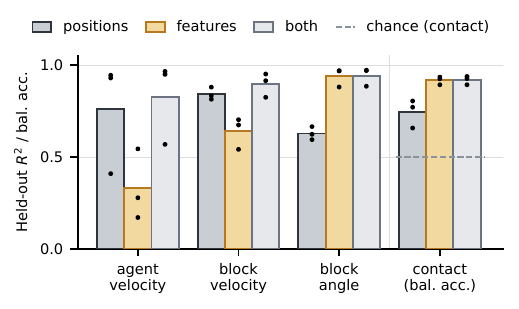}
  \caption{\textbf{What the slots carry} on PushT. Held-out linear ridge probes ($R^2$; balanced accuracy for the discrete contact) fitted on slot positions alone, glimpse features alone, or both.}
  \label{fig:analysis_1}
\end{figure}

\paragraph{What the slots carry.}
Beyond knowing that each slot tracks an entity, we also ask how physical state is split between a slot's position and its glimpse feature. Linear ridge probes fitted on positions alone, features alone, or both (\cref{fig:analysis_1}) reveal a clean division: the velocities of agent and block are read mainly from the positions, while the block's orientation and contact state live mainly in the features. Positions act as explicit geometric keypoints and features keep the local physical state, which also explains why PushT is the task where a position-only cost falls short.

\subsection{Generalization to Real-World Videos}
\label{sec:real}

\begin{figure}[htbp]
  \centering
  \includegraphics[width=\linewidth]{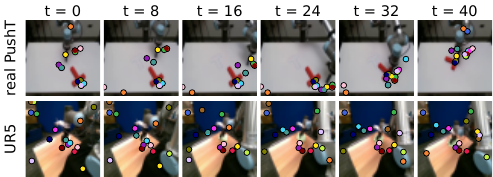}
\caption{\textbf{Self-supervised slot identity on real-world robot videos.} Qualitative slot tracking across frame sequences (sampled every 8 frames) without decoders, explicit trackers, or visual fine-tuning; distinct colors represent individual slot indices. }
\label{fig:real}
\end{figure}

To evaluate whether our self-supervised recipe scales beyond synthetic environments, we train \ours on real-world video datasets collected from physical robotic platforms: a real PushT task~\citep{chi2025diffusion} and the Berkeley UR5 manipulation dataset~\citep{BerkeleyUR5Website}. As visualized in \cref{fig:real}, without any explicit tracking supervision, decoders, or fine-tuning, the learned slots demonstrate clear entity binding under real-world visual complexities and sensor noise.

On real PushT, specific slots persistently track the end-effector ($R^2{=}0.91$) while another group anchors to the T-block across dynamic motion. On Berkeley UR5, dedicated slots follow the moving gripper and its payload, while spare slots stay anchored to static background elements such as the table frame, robot base, and container edges.

\section{Related Work}
\label{sec:related}

\paragraph{Joint-embedding world models.}
Joint-embedding predictive architectures (JEPAs) learn to predict future states directly in a latent space without reconstructing pixels~\citep{lecun2022path}. Early self-supervised methods such as I-JEPA and V-JEPA~\citep{assran2023self,bardes2024revisiting} prevent representation collapse using exponential moving average (EMA) teachers, while VICReg~\citep{bardes2021vicreg} relies on explicit variance and covariance penalties. LeJEPA~\citep{balestriero2025lejepa} replaces these heuristics with non-contrastive SIGReg regularization, which LeWM~\citep{maes2026leworldmodel} adopts to train a single-vector world model from scratch. Alternatively, Delta-JEPA~\citep{zhang2026deltajepa} avoids collapse by decoding actions from latent frame differences, and DINO-WM~\citep{zhou2024dino} avoids encoder training by planning over frozen pretrained DINOv2 features~\citep{oquab2023dinov2}. \ours builds directly on LeWM's training objective, data protocol, and CEM planner, but replaces its global single vector with an ordered set of keypoint slots so that spatial relations are explicitly exposed.

\paragraph{Keypoints, particles, and slots.}
Using spatial soft-argmax keypoints for control dates back to deep spatial autoencoders~\citep{finn2016deep}, with later unsupervised detectors trained via conditional image generation or structural bottlenecks~\citep{jakab2018unsupervised,kulkarni2019unsupervised,zhang2018unsupervised}. Like ours, these detectors assign each keypoint to a fixed network channel, but they rely on pixel reconstruction losses to decide what each channel tracks. Keypoint dynamics have also been combined with model-predictive control~\citep{manuelli2020keypoints}. Deep latent particle models~\citep{daniel2022unsupervised,daniel2023ddlp} extend keypoints with local appearance codes, variational decoders, and explicit trackers for video; LPWM~\citep{daniel2026latent} anchors such particles to fixed spatial proposals for action-conditioned world modeling and acts via goal-conditioned imitation. Similarly, object-centric slot methods isolate entities through pixel reconstruction~\citep{burgess2019monet,locatello2020object} and maintain temporal identity across video frames through recurrent states or previous-frame initialization~\citep{kipf2022conditional,wu2022slotformer}, while attention-routed models such as StarWM~\citep{zhang2026starwm} gate pixel reconstruction toward dynamic regions. C-SWM~\citep{kipf2019contrastive} learns ordered slots without a decoder, but requires contrastive negative sampling and lacks explicit keypoint coordinates. More recent slot-based JEPAs rely on large pretrained backbones: C-JEPA~\citep{nam2026causal} masks object latents extracted by a frozen video slot encoder, and the concurrent Slot-JEPA~\citep{wen2026slotjepa} decomposes V-JEPA patch features into slots supervised by feature reconstruction. In contrast, \ours trains a compact keypoint encoder from scratch, encodes every frame independently without trackers or recurrent initialization, and uses no pixel or feature decoder at any stage.

\paragraph{Set-based costs for latent planning.}
Sampling-based latent MPC methods such as CEM~\citep{hafner2019learning,hansen2024td,rubinstein2004cross,williams2017model} evaluate candidate action sequences by measuring a latent distance between imagined rollouts and the encoded goal~\citep{zhou2024dino,maes2026leworldmodel}. When the latent state is a set of slots, the choice of distance metric determines whether slot identity is used. Permutation-invariant metrics such as Chamfer distance~\citep{fan2017point} or Hungarian matching~\citep{carion2020end} re-pair slots at every step and thus ignore persistent indices, whereas an index-matched cost compares corresponding slots directly. \Cref{sec:identity} compares both strategies on the exact same trained models to isolate the role of slot alignment during planning.

\section{Conclusion}
\label{sec:conclusion}
We introduced \ours, showing that object-centric slot identity in joint-embedding world models can emerge from pairing an ordered keypoint architecture with an index-aligned predictive loss and joint batch regularization, without any decoders or pretrained backbones. By decoupling spatial coordinates from local glimpse features, \ours enables fast trajectory optimization that scales to multi-object interactions, transfers to real-world robot videos, and exhibits invariance to test-time color shifts.

\paragraph{Limitations and future work.}
Because the encoder processes each frame independently, it tells entities apart only by appearance. Furthermore, a planning cost that reads positions alone constrains orientations and multi-joint poses loosely on PushT and Reacher, where thin parts such as Reacher's arm also follow color. Finally, persistent slot identity may form on fixed-scene data: on BridgeData V2~\citep{walke2023bridgedata}, which spans thousands of scenes, scene-to-scene variation already satisfies the batch-level Gaussian target of Stacked SIGReg, leaving no pressure for slots to track moving objects (\cref{app:real}). Adding a feature term to the planning cost, feeding multiple frames to the encoder, and normalizing regularization within scenes are the next steps.

\section*{LLM Usage Statement}
The authors take full responsibility for all submitted content, regardless of any LLM or AI-tool use. Throughout the preparation of this work, Large Language Models and AI tools were utilized across various stages: LLM assistance was used to edit and refine author-produced content for related work and citations, for writing and editing text, code and implementation, experimental design, execution, and analysis, as well as figures and visual materials. The core research ideas were originally conceived by the authors and were discussed with AI tools.
{
    \small
    \bibliographystyle{ieeenat_fullname}
    \bibliography{main}
}

\clearpage
\setlength{\textwidth}{6.5in}
\setlength{\oddsidemargin}{0in}
\setlength{\evensidemargin}{0in}
\onecolumn
\appendix
\makeatletter
\let\section\cvprsection
\let\subsection\cvprsubsection
\let\subsubsection\cvprsubsubsection
\counterwithin{figure}{subsection}
\counterwithin{table}{subsection}
\renewcommand{\thefigure}{\thesubsection.\arabic{figure}}
\renewcommand{\thetable}{\thesubsection.\arabic{table}}
\renewcommand{\theHfigure}{appendix.\thefigure}
\renewcommand{\theHtable}{appendix.\thetable}
\renewcommand{\topfraction}{0.9}
\renewcommand{\bottomfraction}{0.8}
\renewcommand{\textfraction}{0.07}
\renewcommand{\floatpagefraction}{0.8}
\setcounter{topnumber}{3}
\setcounter{bottomnumber}{2}
\setcounter{totalnumber}{5}
\setlength{\@fptop}{0pt}
\setlength{\@fpsep}{12pt plus 2fil}
\makeatother
\setlength{\emergencystretch}{1.5em}

\addtocontents{toc}{\protect\setcounter{tocdepth}{2}}
\begin{center}
  \Large\bfseries Appendix
\end{center}
\vspace{0.5em}
\hrule
\vspace{1em}
\begingroup
\makeatletter
\@starttoc{toc}
\makeatother
\endgroup
\vspace{1em}
\hrule
\vspace{1.5em}

\section{Algorithm Details}
\label{app:algo}

This section specifies the encoder, predictor, training objective, and planner of \ours. \Cref{alg:train,alg:plan} summarize one training step and one planning step.

\paragraph{Keypoint slot encoder.}
The encoder extracts $N{=}16$ slots per frame in two stages: first finding keypoint coordinates $p_n$, and then cropping local features $f_n$ around them. A convolutional backbone of base width 32 with three stride-2 stages maps a $224{\times}224$ RGB image to a $28{\times}28$ grid of $C$-dimensional cell features. To prevent bright regions from dominating the heatmaps, each cell feature is $L_2$-normalized and scaled by $\sqrt{C}$, then projected via a $1{\times}1$ convolution into $N$ spatial heatmaps $H_n$ (\cref{eq:softargmax}). Each cell logit therefore acts as a scaled cosine-like similarity with a learned slot template. Before applying a spatial softmax (temperature 1), we add a learnable bias map $B_n$ to break symmetry across slots. Each $B_n$ is initialized as a Gaussian bump (amplitude 0.2, width 0.3 in normalized coordinates $g_{uv}\in[-1,1]^2$) centered on the $n$-th point of a golden-angle spiral~\citep{VOGEL1979179}. Once $p_n$ is computed, $\Gamma(o, p_n)$ crops a $36{\times}36$ window (0.16 of the image width) centered at $p_n$ and resamples it to $16{\times}16$. A shared lightweight CNN followed by a 256-unit MLP maps this patch to the local descriptor $f_n \in \mathbb{R}^{64}$.

\paragraph{Relational slot predictor.}
The dynamics model is a 6-layer pre-norm transformer (hidden width 192, 8 attention heads) operating on the $N$ slot tokens of \cref{eq:token} plus one action token. To inject spatial geometry into self-attention, each layer applies a shared two-layer MLP $b^h$ to the relative displacement between every pair of slots (\cref{eq:relbias}). This MLP is zero-initialized so that attention starts purely content-based and gradually learns spatial interaction priors; the action token instead uses a learned constant bias. Dropout of $0.1$ is applied to the attention and MLP residuals, and both output heads are zero-initialized (\cref{sec:predictor}). The predictor has 2.75M parameters, bringing the full model to 3.42M parameters.

\paragraph{Objective.}
Each training clip consists of 6 consecutive frames, which yields two overlapping 5-frame rollout windows (2 context frames followed by $K{=}3$ predicted steps, \cref{eq:rollout}). In \cref{eq:pred}, the prediction loss compares each predicted slot $n$ directly against encoded slot $n$ at every rollout step. Position and feature mean squared errors (averaged over rollout steps, slots, and coordinates) are weighted by $w_p{=}10$ and $w_f{=}4$. For regularization, we use the SIGReg statistic from LeJEPA~\citep{balestriero2025lejepa}, which runs an Epps--Pulley normality test along 1024 random unit directions (redrawn at every step) using 17 integration knots. Stacked SIGReg (\cref{eq:stacked}) applies this test across the batch to the 32-dimensional concatenated positions $P/\sigma_p$ and the 1024-dimensional concatenated features $F$ of each frame, with $\lambda_p{=}\lambda_f{=}0.2$ and $\sigma_p{=}0.55$ (roughly a quarter of the image width). Both networks are trained end-to-end from pixels without a decoder, EMA teacher, or stop-gradient.

\begin{algorithm}[!htbp]
\caption{One training step of \ours}
\label{alg:train}
\begin{algorithmic}[1]
\REQUIRE Batch of clips $(o_{1:T},a_{1:T})$, encoder $f_\theta$, predictor $T_\psi$, rollout horizon $K$
\STATE $z_t=\{(p_{t,n},f_{t,n})\}_{n=1}^{N}\gets f_\theta(o_t)$ for every frame independently
\STATE $\hat z_{t-1},\hat z_{t}\gets z_{t-1},z_{t}$ \hfill (two observed context frames)
\FOR{$k=1$ \TO $K$}
  \STATE $\hat z_{t+k}\gets T_\psi(\hat z_{t+k-2},\hat z_{t+k-1},a_{t+k-1})$ \hfill (\cref{eq:rollout})
\ENDFOR
\STATE $\mathcal{L}_{\text{pred}}\gets\frac{1}{KN}\sum_{k=1}^{K}\sum_{n=1}^{N}\big(\tfrac{w_p}{2}\|\hat p_{t+k,n}-p_{t+k,n}\|^2+\tfrac{w_f}{d}\|\hat f_{t+k,n}-f_{t+k,n}\|^2\big)$ \hfill (index-matched; $d{=}64$)
\STATE $P\gets[p_1;\dots;p_N]/\sigma_p$ and $F\gets[f_1;\dots;f_N]$ for every encoded frame in the batch
\STATE $\mathcal{L}\gets\mathcal{L}_{\text{pred}}+\lambda_p\,\mathrm{SIGReg}(\{P\})+\lambda_f\,\mathrm{SIGReg}(\{F\})$ \hfill (\cref{eq:stacked})
\STATE Update $\theta$ and $\psi$ via AdamW on $\nabla\mathcal{L}$ (gradients flow through both predictions and targets)
\end{algorithmic}
\end{algorithm}

\begin{algorithm}[!htbp]
\caption{Planning with the slot-matched cost (one replanning step)}
\label{alg:plan}
\begin{algorithmic}[1]
\REQUIRE Current frame $o_t$, goal image $o^g$, horizon $H$, CEM samples $M$, elites $E$, iterations $I$
\STATE $z_t\gets f_\theta(o_t)$;\quad $z^g\gets f_\theta(o^g)$ \hfill (goal encoded independently)
\STATE Initialize Gaussian $\mathcal{N}(\mu,\sigma^2)$ over action sequences $a_{t:t+H-1}$
\FOR{$i=1$ \TO $I$}
  \STATE Sample $M$ action sequences and roll each out with $T_\psi$ from $(z_t,z_t)$ \hfill (zero initial velocity)
  \STATE Score each rollout by $C=\frac{1}{N}\sum_{n}\|\hat p_{t+H,n}-p^g_n\|_2$ \hfill (\cref{sec:plan}; feature term: \cref{app:feature_cost})
  \STATE Refit $\mu,\sigma$ to the $E$ lowest-cost sequences
\ENDFOR
\STATE Execute all $H$ action blocks of $\mu$, observe the next frame, and replan
\end{algorithmic}
\end{algorithm}

\paragraph{Planner.}
Following LeWM's evaluation protocol, we use the CEM planner from \texttt{stable-}\allowbreak\texttt{worldmodel} with $M{=}300$ samples, $I{=}30$ iterations, and $E{=}30$ elites. Each plan spans $H{=}5$ action blocks, where each action block is repeated for 5 environment steps (or 2 steps on Balls2D). Because the planner only observes the current frame $o_t$ at planning time, the first rollout step starts from $(z_t, z_t)$, which initializes every slot with zero velocity. By default, the agent executes the entire 5-block plan before replanning from the resulting observation. The sole algorithmic difference from LeWM lies in the trajectory cost: instead of computing distance between single global vectors, \ours compares each predicted slot $n$ directly against goal slot $n$.

\paragraph{Architectural and training differences from LeWM.}
Beyond replacing the single latent vector with ordered slots, \ours modifies five components of LeWM:
\begin{itemize}
  \item \textbf{Encoder:} ViT-tiny with BatchNorm projectors on the encoder and predictor outputs is replaced by our keypoint CNN, with no projectors.
  \item \textbf{Predictor:} A 16-head transformer over three frame embeddings, conditioned on the action through AdaLN, is replaced by an 8-head transformer over two frames of slot tokens with relative-position bias and the action as an extra token.
  \item \textbf{Prediction loss:} Single-step teacher forcing is replaced by a $K{=}3$ autoregressive rollout with index-matched losses ($w_p{=}10$, $w_f{=}4$).
  \item \textbf{Regularizer:} A single SIGReg term on the global vector (weight 0.09) is replaced by Stacked SIGReg on scaled positions ($\sigma_p$) and features (weight 0.2 each).
  \item \textbf{Optimizer:} Learning rate, weight decay, and batch size change from $5{\times}10^{-5}$, $10^{-3}$, 128 to $3{\times}10^{-4}$, $10^{-4}$, 64.
\end{itemize}
All remaining components are kept identical to LeWM, including the datasets and data preprocessing, the two-term objective structure and SIGReg statistic, predictor dropout ($0.1$), mixed-precision training, gradient clipping, the absence of decoders, EMA targets, or stop-gradients, and the CEM planner and evaluation protocol.

\section{Experiment details}
\label{app:experiment}
\subsection{Hyperparameters}
\label{app:para}

\Cref{tab:hyper} lists every hyperparameter. They are fixed across all tasks. Only the number of epochs and the frame skip follow each dataset. The values were never tuned on specific tasks or real videos.

\begin{table}[!htbp]
\centering
\begin{tabular}{@{}lll@{}}
\toprule
Training & epochs & 10 (Balls2D push 60; real PushT 30, UR5 40) \\
& batch size & 64 \\
& optimizer & AdamW, lr $3{\times}10^{-4}$, wd $10^{-4}$ \\
& gradient clipping, precision & 1.0, mixed \\
& frame skip & 5 (Balls2D and real video 2) \\
& history & 2 frames \\
& prediction loss & $K{=}3$ rollout, index-matched, $w_p{=}10$, $w_f{=}4$ \\
& regularizer & Stacked SIGReg, $\lambda_p{=}\lambda_f{=}0.2$, $\sigma_p{=}0.55$ \\
& SIGReg statistic & 1024 directions, 17 knots \\
& predictor dropout & 0.1 \\
\midrule
Model & latent & $N{=}16$ slots, $p_n\in[-1,1]^2$, $f_n\in\mathbb{R}^{64}$ \\
& encoder & CNN, width 32, 3 stride-2 stages, $28{\times}28$ heatmaps \\
& glimpse & 36 px window $\to 16{\times}16$, CNN + MLP of width 256 \\
& predictor & transformer, width 192, depth 6, 8 heads \\
& parameters & 3.42M (predictor 2.75M) \\
\midrule
Planning & CEM & 300 samples, 30 iterations, 30 elites \\
& horizon & 5 action blocks of 5 steps; whole plan executed, then replan \\
& episodes & goal 25 steps ahead, budget 50 steps, 500 paired episodes per seed \\
\bottomrule
\end{tabular}
\caption{\textbf{Hyperparameters} of \ours.}
\label{tab:hyper}
\end{table}
\paragraph{Compute.}
Training ran on H100 and A100 nodes of clusters, one GPU per run; a ten-epoch PushT run takes about 13 hours on an H100. The Balls2D, real-video and occlusion runs used V100s in mixed precision.

\subsection{Environments}
\label{app:env}
\subsubsection{LeWM benchmark}
The four tasks and their offline datasets follow LeWM~\citep{maes2026leworldmodel} and run through \texttt{stable-}\allowbreak\texttt{worldmodel} using the same data pipeline: \emph{Two-Room}~\citep{sobal2026learning} (a point agent navigates through a doorway between two rooms), \emph{Reacher} (the two-link arm from the DeepMind Control Suite~\citep{tassa2018deepmind} reaches a target configuration), \emph{PushT}~\citep{chi2025diffusion} (a circular end-effector pushes a T-shaped block to a goal pose), and \emph{Cube} (a 3-D robotic arm relocates a cube in OGBench~\citep{park2025ogbench}). Start and goal frames are sampled 25 steps apart from dataset trajectories, with an execution budget of 50 steps and success measured by each task's native criterion. All models are evaluated on the same 500 start-to-goal pairs per training seed.

\begin{figure}[!htbp]
  \centering
  \includegraphics[width=0.64\linewidth]{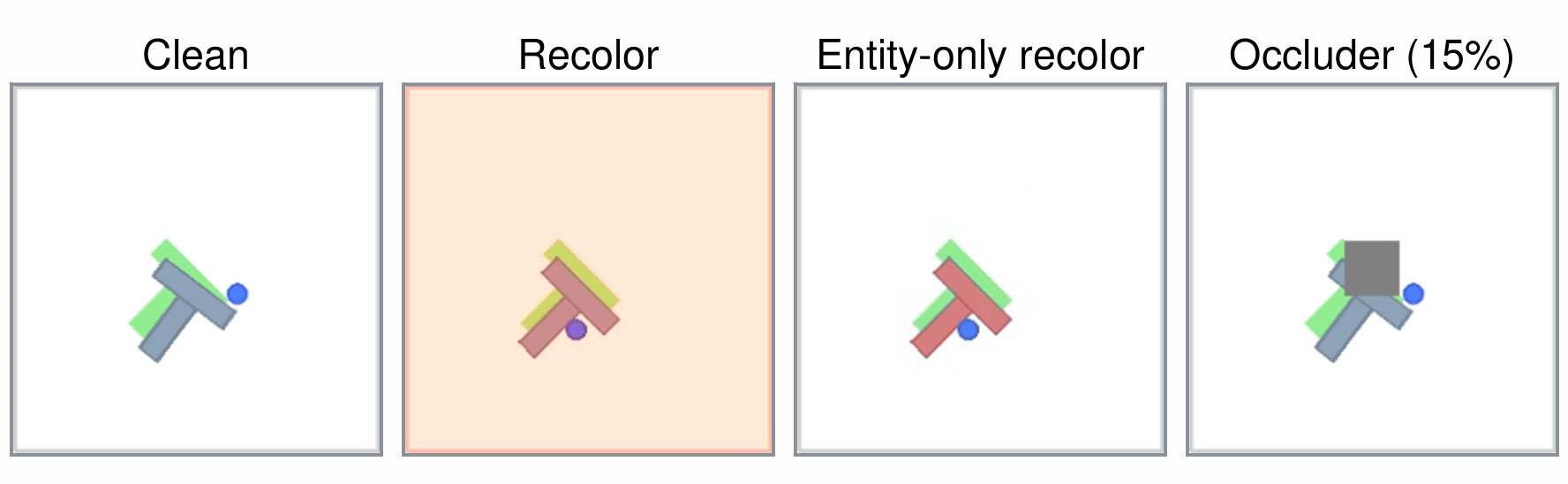}
  \caption{\textbf{Test-time shifts} painted on a PushT frame: whole-image recolor, object recolor, occluder.}
  \label{fig:shifts}
\end{figure}

\paragraph{Test-time shifts.}
The visual shifts evaluated in \cref{sec:bench,app:occlusion} are rendered onto images at test time and never seen during training (\cref{fig:shifts}). They are a uniform color cast over the entire goal image (\emph{goal recolor}), the same color cast on a single foreground object (\emph{object recolor}: the T-block, cube, arm, or agent), and a gray square at the center of the observation and of the goal image, with sides 15\% of the image side (\emph{occluder}). Each shift is evaluated on 200 paired episodes per seed.

\subsubsection{Balls2D}
\begin{figure}[!htbp]
  \centering
  \includegraphics[width=0.62\linewidth]{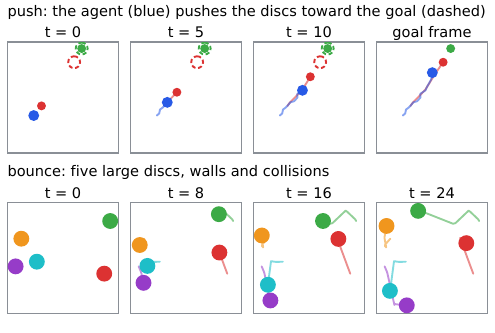}
  \caption{\textbf{Balls2D.} Top: a push episode where the blue agent disc pushes the red disc toward its position in the goal frame (dashed rings). Bottom: five large discs bouncing off the walls and off each other. Lines trace trajectories from the first frame, and $t$ counts environment steps.}
  \label{fig:balls_env}
\end{figure}

The arena is $224{\times}224$ pixels on a white background (\cref{fig:balls_env}). Discs have radius 9 (or 16 in the collision variant) and are rendered anti-aliased in fixed distinct colors, while the blue agent disc (radius 11) executes 2-D velocity actions of up to 8 pixels per step. In \emph{bounce} mode, each disc starts at a random position and direction with a speed of 3 to 6 pixels per frame and reflects elastically off the walls; the five-disc collision variant adds equal-mass elastic collisions between discs. In \emph{push} mode, discs experience friction (velocity decays by 15\% per step and stops below 0.2 pixels) and move only upon contact with the agent, inheriting the agent's velocity component along the contact normal. Training data is generated by a scripted policy that moves toward a random disc and pushes it in a random direction. Each setting comprises 500 training episodes of 64 frames and 60 held-out test clips, with simulator ground-truth coordinates saved solely for evaluation. A push episode counts as a success when every disc lies within 16 pixels of its position in the goal frame (sampled 15 steps ahead) within a budget of 50 steps, evaluated across 200 paired episodes per seed.

\subsubsection{Real robot video.}
Real PushT uses the LeRobot release of the dataset from~\citet{chi2025diffusion}, consisting of 136 episodes recorded from a fixed camera and decoded at frame skip 2. Berkeley UR5~\citep{BerkeleyUR5Website} contains 997 episodes captured in a single scene (frame skip 2). For BridgeData V2~\citep{walke2023bridgedata}, we use a 5,000-episode subset spanning many different kitchens.

\subsection{Baselines and evaluation protocol}
\label{app:baselines}

\paragraph{Benchmark baselines.}
All baselines are evaluated under our exact evaluator and episode seeds:
\begin{itemize}
  \item \textbf{LeWM:} We retrain LeWM from scratch using its released configuration and 10-epoch budget. Our retrained models reproduce the published results (92.0\% on PushT and 86.5\% on Two-Room), outperforming the public checkpoints by 4 to 8 points (\cref{tab:bench}); we therefore use the retrained models for paired comparisons.
  \item \textbf{Delta-JEPA~\citep{zhang2026deltajepa} and DINO-WM~\citep{zhou2024dino}:} We evaluate the official released checkpoints using the authors' model code and image normalization. Because a single CEM solve in DINO-WM takes roughly 40 seconds, we evaluate it on 200 episodes per seed instead of 500.
  \item \textbf{C-JEPA~\citep{nam2026causal}:} Since only the PushT checkpoint was released, we evaluate that checkpoint on our 500 PushT episodes (scoring 85.4\% with one masked slot, versus 73.2\% with zero and 82.8\% with two). For Two-Room, Reacher, and Cube, we train C-JEPA from scratch on our datasets using the authors' two-stage pipeline: first training VideoSAUR~\citep{zadaianchuk2023object} (4, 4, and 5 slots, respectively) for 50k steps on frozen DINOv2-S/14 features~\citep{oquab2023dinov2}, and then training the masked-slot predictor for 20 epochs (three-frame history, one masked slot, frame skip 5). Planning uses Hungarian matching as in the official release.
\end{itemize}

\paragraph{Balls2D baselines.}
On Balls2D, every model is trained from scratch on the same 500 episodes per setting using its published recipe, with only DINO-WM and C-JEPA retaining their frozen DINOv2 encoders. Free-motion prediction models train for 10 epochs (matching the benchmark), while push models train for 60 epochs so that no baseline is penalized by an epoch budget tuned for datasets seventy times larger:
\begin{itemize}
  \item \textbf{Delta-JEPA and DINO-WM:} Both are trained using the authors' official trainers on our episodes (frame skip 2, batch size 64). DINO-WM is trained without proprioceptive inputs, and Delta-JEPA is trained in \texttt{bf16} because its action-decoding objective collapses under \texttt{fp16}.
  \item \textbf{C-JEPA:} Following the released pipeline, we train VideoSAUR with $K{+}2$ slots for 50k steps on frozen DINOv2-S/14 features at $196{\times}196$ resolution, followed by the masked-slot predictor for 300 epochs with one masked slot, and plan using Hungarian matching.
  \item \textbf{Position readout probes:} For free-motion prediction, baseline disc coordinates are extracted using the probe architecture that fits the training clips best: an MLP on single-vector embeddings (LeWM), a per-disc spatial heatmap probe on DINO-WM's patch grid, and a permutation-invariant DeepSets probe on C-JEPA's slot set. All probes are fitted on training clips and evaluated on held-out clips, whereas \ours reads coordinates directly from each disc's assigned slot without any probe.
\end{itemize}

\paragraph{Pairing and seeds.}
Every comparison is paired: identical start states, goals and episode seeds for every model. Every model trained by us has three training seeds and means are over these seeds.

\paragraph{Planning time.}
Planning time is the wall time of one CEM solve. Because evaluation runs land on different nodes under different loads, the main text reports the three from-scratch models benchmarked back to back on one H100 SXM node, three repeats each.

\section{Results}
\label{results}
\subsection{Balls2D}
\label{app:balls2d}

\paragraph{Push planning at every disc count.}
\Cref{tab:balls_push} gives push success for one, two and four discs with every seed. \ours is ahead of the two single-vector models at every count and level with DINO-WM, which plans over frozen pretrained features; paired sign tests against \ours on the shared episodes give $p<10^{-6}$ for LeWM and Delta-JEPA at every count, $p\le0.008$ for C-JEPA and $p\ge0.09$ for DINO-WM. LeWM stays within a few points of a random policy.
\begin{table}[!htbp]
\centering
\begin{tabular}{@{}lccc@{}}
\toprule
& \textbf{1 disc} & \textbf{2 discs} & \textbf{4 discs} \\
\midrule
\ours & \textbf{75.8} {\scriptsize(75.5 / 76.0 / 76.0)} & \textbf{71.7} {\scriptsize(74.5 / 68.5 / 72.0)} & \textbf{69.0} {\scriptsize(73.0 / 67.5 / 66.5)} \\
LeWM & 42.7 {\scriptsize(44.5 / 42.0 / 41.5)} & 44.5 {\scriptsize(47.5 / 46.5 / 39.5)} & 32.5 {\scriptsize(32.0 / 33.0 / 32.5)} \\
Delta-JEPA & 58.3 {\scriptsize(58.5 / 58.0 / 58.5)} & 57.5 {\scriptsize(58.0 / 56.0 / 58.5)} & 56.7 {\scriptsize(57.0 / 56.0 / 57.0)} \\
DINO-WM$^\ast$ & 74.0 {\scriptsize(75.0 / 74.0 / 73.0)} & \textbf{71.7} {\scriptsize(74.0 / 67.5 / 73.5)} & 65.0 {\scriptsize(64.0 / 63.0 / 68.0)} \\
C-JEPA$^\ast$ & 63.5 {\scriptsize(67.0 / 61.5 / 62.0)} & 66.3 {\scriptsize(66.5 / 67.5 / 65.0)} & 61.3 {\scriptsize(64.0 / 60.0 / 60.0)} \\
\midrule
random actions & 30.5 & 41.5 & 35.0 \\
do nothing & 20.9 & 27.4 & 24.9 \\
\bottomrule
\end{tabular}
\caption{\textbf{Balls2D push success} (\%), goal 15 steps ahead, 16-pixel tolerance, budget 50 steps, 200 paired episodes per seed; mean over 3 seeds. $^\ast$Built on frozen pretrained DINOv2 features. ``Do nothing'' is the share of goals already met by the discs' residual motion.}
\label{tab:balls_push}
\end{table}

\begin{figure}[!htbp]
  \centering
  \includegraphics[width=\linewidth]{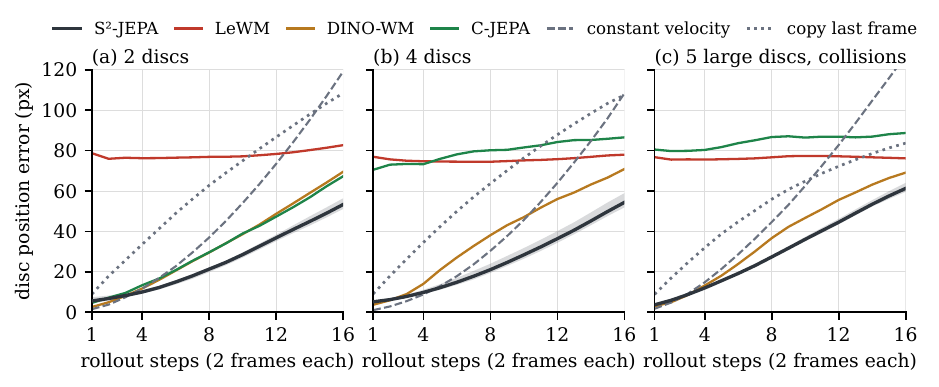}
  \caption{\textbf{Free-motion prediction on two, four and five discs} (the main text shows two and five at eight steps). Rollout error of the disc positions over 16 latent steps from two observed frames, ten-epoch models: \ours (mean and range over three seeds) and the baselines read out with the probe that fits the training clips best. Delta-JEPA does not apply to action-free motion and is not shown.}
  \label{fig:balls_pred}
\end{figure}

\paragraph{Free-motion prediction at every disc count and step.}
\Cref{fig:balls_pred,tab:balls_pred} extend \cref{fig:balls}a to four discs and across all rollout horizons. Each model is rolled out open-loop from two observed frames without actions, and predicted disc coordinates are compared against ground truth on the 60 held-out clips. At one step, \ours's error stays within a few pixels of the encoder's own localization error. By step 4, it is more accurate than every learned baseline. By step 8, it outperforms constant-velocity extrapolation as well, because wall bounces and collisions have changed the discs' velocities. The baselines fail in distinct ways:
\begin{itemize}
  \item \textbf{DINO-WM:} Its frozen patch grid captures bounces, but its predictions drift 8 to 17 pixels behind \ours from step 8 onward.
  \item \textbf{C-JEPA:} Its slot set tracks disc positions with two discs, but fails with four or five discs, where every probe stays near the ~75-pixel error of random guessing.
  \item \textbf{LeWM:} After ten epochs, its single-vector embedding holds no recoverable disc positions, leaving both position probes and rollout retrieval at chance. Notably, this is not representation collapse: the embedding retains an effective rank of 35 to 38 (out of 192 dimensions) with most variance occurring across frames within the same clip, meaning it changes as the discs move, yet neither linear nor MLP probes can decode multi-disc coordinates on held-out clips.
  \item \textbf{Delta-JEPA:} It cannot be applied to action-free motion because its only anti-collapse mechanism is a decoder trained to predict actions from latent frame differences. When all actions are zero, a trivial constant embedding satisfies this objective, and its representation indeed collapses (linear probes achieve $R^2 \le 0.002$ even on the training clips).
\end{itemize}

\begin{table}[!htbp]
\centering
\resizebox{\linewidth}{!}{%
\begin{tabular}{@{}llcccccc@{}}
\toprule
\textbf{setting} & \textbf{model} & \textbf{bound} & \textbf{encoder} & \textbf{1} & \textbf{4} & \textbf{8} & \textbf{16} \\
\midrule
2 discs & \ours & 2/2 & 4.9 & 5.6 & \textbf{10.0} & \textbf{21.3} & \textbf{53.3} \\
 & DINO-WM$^\ast$ (heatmap probe) & & & 2.6 & 11.7 & 29.5 & 69.5 \\
 & C-JEPA$^\ast$ (DeepSets probe) & & & 4.6 & 13.4 & 29.7 & 67.2 \\
 & LeWM (MLP probe) & & & 78.7 & 76.2 & 76.9 & 82.6 \\
 & constant velocity / copy last & & & 1.5 / 9.0 & 11.7 / 33.5 & 36.9 / 62.7 & 119.0 / 108.4 \\
\midrule
4 discs & \ours & 4/4 & 4.7 & 5.1 & \textbf{9.8} & \textbf{21.1} & \textbf{54.3} \\
 & DINO-WM$^\ast$ (heatmap probe) & & & 3.7 & 14.0 & 38.1 & 70.8 \\
 & C-JEPA$^\ast$ (DeepSets probe) & & & 70.5 & 73.2 & 80.1 & 86.5 \\
 & LeWM (MLP probe) & & & 76.9 & 74.7 & 74.4 & 77.9 \\
 & constant velocity / copy last & & & 1.0 / 9.1 & 8.8 / 34.5 & 30.4 / 63.7 & 108.3 / 107.5 \\
\midrule
5 large discs, & \ours & 5/5 & 2.8 & 3.7 & \textbf{12.0} & \textbf{27.3} & \textbf{61.3} \\
collisions & DINO-WM$^\ast$ (heatmap probe) & & & 2.9 & 13.2 & 36.6 & 69.1 \\
 & C-JEPA$^\ast$ (DeepSets probe) & & & 80.5 & 80.3 & 86.7 & 88.7 \\
 & LeWM (MLP probe) & & & 76.7 & 75.5 & 76.6 & 76.1 \\
 & constant velocity / copy last & & & 1.7 / 8.9 & 14.8 / 31.9 & 44.6 / 55.9 & 127.1 / 83.6 \\
\midrule
8 discs & \ours & 7/8 & 14 & 14.0 & 17.1 & 26.2 & 52.5 \\
4-disc model on 6 discs & \ours & 4/6 & 32 & 32.7 & 37.9 & 49.1 & 72.3 \\
8-disc model on 4 discs & \ours & 4/4 & 3.8 & 4.1 & 8.5 & 22.2 & 58.1 \\
\bottomrule
\end{tabular}}
\caption{\textbf{Balls2D free-motion prediction}: disc position error (pixels) after 1, 4, 8 and 16 latent steps (two frames each) from two observed frames, 60 held-out clips. ``Bound'': discs tracked by some slot at identity score $R^2{\ge}0.9$; ``encoder'': the error of the encoder on the same frames without any rollout. $^\ast$Frozen pretrained DINOv2 features.}
\label{tab:balls_pred}
\end{table}

\paragraph{How many objects a model tracks.}
The last rows of \cref{tab:balls_pred} change the number of discs. A model trained on eight discs binds seven of them with sixteen slots and all four when shown four, but the four-disc model binds four of six discs: a model tracks about as many objects as it was trained on.

\paragraph{Identical discs and the bias maps.}
The discs in \cref{sec:balls} differ in color. To isolate what the encoder needs in order to keep entities apart, we train \ours on four-disc free motion under four additional settings (three seeds each, using the same recipe and training length as \cref{sec:balls}):
\begin{itemize}
  \item \textbf{Colored, no $B_n$:} removing the spatial bias maps $B_n$ while keeping distinct disc colors;
  \item \textbf{One color, free:} giving all four discs the exact same color in the open arena;
  \item \textbf{One color, lanes:} giving all discs the same color, but confining each disc to its own horizontal lane so that no two discs ever cross;
  \item \textbf{One color, lanes, no $B_n$:} combining horizontal lanes with the removal of $B_n$.
\end{itemize}
\Cref{tab:balls_identity} reports the resulting identity score (\cref{sec:identity}) for each disc on the test episodes.
\begin{table}[!htbp]
  \centering
  \begin{tabular}{@{}llcccc@{}}
    \toprule
    \textbf{Discs} & $\boldsymbol{B_n}$ & \textbf{disc 1} & \textbf{disc 2} & \textbf{disc 3} & \textbf{disc 4} \\
    \midrule
    colored, free & on  & 1.00 & 1.00 & 1.00 & 1.00 \\
    colored, free & off & 1.00 & 1.00 & 1.00 & 1.00 \\
    \midrule
    one color, free  & on  & 0.27 & 0.21 & 0.27 & 0.24 \\
    one color, lanes & on  & 0.52 & 0.30 & 0.35 & 0.74 \\
    one color, lanes & off & 0.75 & 0.31 & 0.37 & 0.56 \\
    \bottomrule
  \end{tabular}
  \caption{\textbf{Identity score of each disc} on Balls2D free motion with four discs, mean over three seeds. In the lane settings, disc 1 moves in the top lane and disc 4 in the bottom lane.}
  \label{tab:balls_identity}
\end{table}

Removing $B_n$ leaves entity binding completely unchanged: every disc is tracked by a dedicated slot in every seed, multiple slots share each disc, and spare slots remain nearly still. Thus, the bias maps only set where slots start at initialization, whereas the training objective determines which entity each slot binds to.

When all discs share one color, tracking fails in every seed. Because the discs look identical, each slot's heatmap activates on all four discs simultaneously, and the spatial soft-argmax collapses to their average position. Most slots simply follow the centroid of the group instead of any individual disc. Confining each disc to its own horizontal lane separates them spatially, but binding then depends on lane location: discs in the top and bottom lanes are tracked partially, whereas those in the two inner lanes are not, and removing $B_n$ makes little difference.

Because heatmap $H_n$ is computed by matching cell features against a learned per-slot template, each slot index carries an appearance template shaped by the training objective. Consequently, a per-frame encoder separates entities primarily by appearance and only weakly by position. Keeping identical objects apart requires a multi-frame encoder capable of carrying an entity's identity from one frame to the next.

\subsection{LeWM benchmark}
\label{app:bench_seeds}

\Cref{tab:bench} gives the planning success behind \cref{fig:planning} with every seed and  \cref{tab:recolour} the recolored goals behind \cref{fig:robust} per task.

\begin{table}[!htbp]
\centering
\resizebox{\linewidth}{!}{%
\begin{tabular}{@{}lccccc@{}}
\toprule
& \textbf{Two-Room} & \textbf{PushT} & \textbf{Reacher} & \textbf{Cube} & \textbf{mean} \\
\midrule
\ours & 99.2 {\scriptsize(98.4 / 99.4 / 99.8)} & 82.6 {\scriptsize(76.4 / 84.2 / 87.2)} & 81.1 {\scriptsize(80.8 / 83.8 / 78.8)} & 71.0 {\scriptsize(72.8 / 69.0 / 71.2)} & 83.5 \\
LeWM, retrained & 86.5 {\scriptsize(85.8 / 87.6 / 86.2)} & 92.0 {\scriptsize(92.0 / 92.2 / 91.8)} & 84.3 {\scriptsize(83.4 / 84.0 / 85.6)} & 67.7 {\scriptsize(66.6 / 69.6 / 66.8)} & 82.6 \\
LeWM, released & 81.4 & 83.0 & 81.0 & 65.4 & 77.7 \\
Delta-JEPA, released & 100.0 & 92.4 & 83.0 & 79.8 & 88.8 \\
DINO-WM$^\ast$, released (200 episodes) & 100.0 & 73.5 & 77.0 & 74.5 & 81.3 \\
C-JEPA$^\ast$ & 99.8 & 85.4 & 87.2 & 69.8 & 85.6 \\
\bottomrule
\end{tabular}}
\caption{\textbf{Planning success on the LeWM benchmark} (\%), 500 paired episodes per seed. C-JEPA: the released checkpoint on PushT, trained by us on the other three tasks (one seed). $^\ast$Frozen pretrained DINOv2 features.}
\label{tab:bench}
\end{table}

\begin{table}[!htbp]
\centering
\begin{tabular}{@{}lcccccccc@{}}
\toprule
& \multicolumn{2}{c}{\textbf{Two-Room}} & \multicolumn{2}{c}{\textbf{PushT}} & \multicolumn{2}{c}{\textbf{Reacher}} & \multicolumn{2}{c}{\textbf{Cube}} \\
\cmidrule(lr){2-3}\cmidrule(lr){4-5}\cmidrule(lr){6-7}\cmidrule(lr){8-9}
& goal & object & goal & object & goal & object & goal & object \\
\midrule
\ours & \textbf{99.5} & 99.2 & 60.3 & \textbf{74.3} & 7.8 & 23.7 & 44.3 & 67.0 \\
LeWM, retrained & 51.7 & 83.0 & 3.8 & 11.8 & 8.8 & 69.3 & 40.3 & 59.8 \\
Delta-JEPA, released & 34.0 & \textbf{100.0} & 6.0 & 25.0 & 9.0 & 16.0 & 38.0 & 64.0 \\
DINO-WM$^\ast$, released & \textbf{100.0} & \textbf{100.0} & \textbf{76.0} & \textbf{74.0} & \textbf{80.0} & \textbf{82.0} & \textbf{74.0} & \textbf{75.5} \\
\bottomrule
\end{tabular}
\caption{\textbf{Planning with a recolored goal} (\%), 200 paired episodes per seed, mean over three seeds for \ours and LeWM. \emph{Goal}: color cast over the whole goal image (\cref{fig:robust}); \emph{object}: the same kind of cast on one object only (the agent in Two-Room, the T-block in PushT, the arm in Reacher, the cube in Cube). $^\ast$Frozen pretrained DINOv2 features.}
\label{tab:recolour}
\end{table}

\paragraph{Recolored goals per task.}
Adding a color tint to the whole goal image hurts the single-vector models trained from scratch on Two-Room, PushT, and Cube, because a tinted global vector no longer matches any reachable state seen during training. Because \ours scores plans using only slot positions (and those positions survive the tint), Two-Room stays nearly unchanged and PushT keeps most of its success, while Cube drops moderately for all models trained from scratch. On Reacher, however, the full-image tint breaks every model trained from scratch, because it changes the color of the whole background and pulls keypoints off the thin arm.

Recoloring just one object separates these two effects. On PushT, changing only the T-block's color still hurts the single-vector baselines while leaving \ours largely unaffected, because its keypoints stay on the block. On Reacher, changing only the thin arm's color barely affects LeWM's global vector (since the arm takes up only a tiny part of the image), whereas \ours loses most of its success because keypoints on thin parts follow color. Across all four tasks, \ours clearly beats the baselines trained from scratch on average under both color shifts, especially the full-image tint, while DINO-WM's pretrained features are unaffected by any color change.

\section{Ablation Studies, Analysis and Generalization Tests}
\label{app:ablations}
\subsection{Planning with a feature term in the cost}
\label{app:feature_cost}

The planning cost in \cref{sec:plan} compares slot positions only. At test time, we can also add a feature distance term $\frac{\lambda}{N}\sum_n\|\bar f_{t+H,n}-\bar f^g_n\|_2$ using unit-normalized features $\bar f=f/\|f\|_2$ on the exact same trained models. \Cref{tab:costs} shows the results for $\lambda{=}0.1$ and $\lambda{=}1$.

Adding this feature term improves average success across the four tasks (87.0\% at $\lambda{=}1$, compared to 83.5\% with positions alone, 82.6\% for LeWM, and 85.6\% for C-JEPA). It helps most on Reacher, where the goal is an arm pose, and on Cube; it also brings a small gain on PushT, while slightly hurting Two-Room, where the goal is just a 2-D location. This matches the linear probes in \cref{fig:analysis_1}: object orientation and contact state live in the glimpse features rather than the slot positions.

Comparing the last two columns of \cref{tab:costs} also shows the relative roles of positions and features during planning. Shuffling the goal feature indices while keeping positions aligned lowers success moderately, because the matched positions still guide objects toward the right locations. By contrast, shuffling the goal position indices causes planning to collapse on PushT and Reacher. Thus, slot positions act as the primary driver of planning, while glimpse features serve as a secondary refinement for fine pose and contact. Finally, we compare our index-matched cost against a Chamfer distance that includes the same 0.1 feature term inside its matching step. On Two-Room, Reacher, and Cube, adding features lets Chamfer matching recover slot correspondence and match or slightly beat index matching. On PushT, however, index matching stays far ahead, showing that contact-rich manipulation still depends on persistent slot indices.
\begin{table}[!htbp]
\centering
\resizebox{\linewidth}{!}{%
\begin{tabular}{@{}lccccccc@{}}
\toprule
& \textbf{M} & \textbf{M+0.1f} & \textbf{M+1f} & \textbf{C} & \textbf{C+0.1f} & \textbf{M+1f, features perm.} & \textbf{M, positions perm.} \\
\midrule
Two-Room & 99.2$\pm$0.7 & 98.7$\pm$0.8 & 96.0$\pm$2.1 & 99.7$\pm$0.3 & 99.7$\pm$0.6 & 95.1$\pm$1.4 & 63.3$\pm$17.0 \\
PushT & 82.6$\pm$5.6 & 85.3$\pm$4.7 & 85.3$\pm$3.3 & 63.2$\pm$8.8 & 69.9$\pm$7.1 & 66.9$\pm$8.8 & 7.5$\pm$2.3 \\
Reacher & 81.1$\pm$2.5 & 84.2$\pm$2.3 & 89.3$\pm$2.5 & 79.0$\pm$4.5 & 87.3$\pm$0.9 & 73.6$\pm$7.3 & 11.6$\pm$0.5 \\
Cube & 71.0$\pm$1.9 & 75.0$\pm$1.6 & 77.5$\pm$3.4 & 70.8$\pm$3.1 & 76.5$\pm$1.5 & 65.1$\pm$3.3 & 49.7$\pm$2.1 \\
\bottomrule
\end{tabular}}
\caption{\textbf{Planning costs on the same trained models} (\%), 500 paired episodes per seed, mean$\pm$s.d.\ over three seeds. M: index-matched positions (the main text's cost); C: Chamfer over positions; +$w$f: feature term of weight $w$ (inside the matching distance for C). The last two columns shuffle the goal's feature indices (with positions still matched) or its position indices.}
\label{tab:costs}
\end{table}
\subsection{Occlusion}
\label{app:occlusion}

\subsubsection{An occluder on the benchmark.}
\begin{figure}[!htbp]
  \centering
  \includegraphics[width=0.75\linewidth]{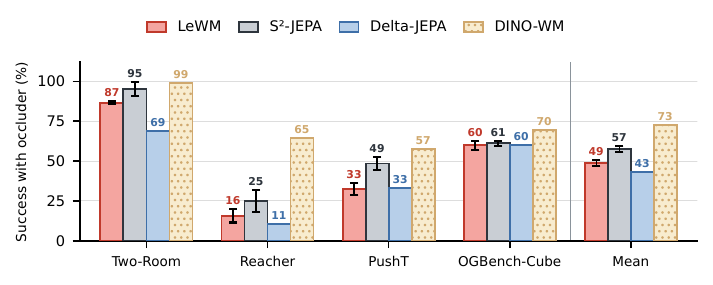}
  \caption{\textbf{Planning with an occluder} (a central gray square with sides 15\% of the image side) on the four benchmark tasks and their mean (success in \%, 200 paired episodes per seed; clean success in \cref{fig:planning}). \ours and LeWM: mean and s.d.\ over three seeds; Delta-JEPA and DINO-WM: released checkpoints. Dotted: frozen pretrained DINOv2 features.}
  \label{fig:occ_bench}
\end{figure}

A gray square at the center of the image, with sides 15\% of the image side, is drawn over every observation and over the goal image at test time (\cref{fig:occ_bench}). A cost that still sees part of the agent keeps planning: averaged over the four tasks \ours is ahead of both single vectors trained from scratch. The gain is on Two-Room, PushT and Reacher, where the visible part of the agent still fixes the positions the cost compares; the three models are level on Cube. DINO-WM's pretrained features are the most robust to the occluder.

\subsubsection{Balls2D with occluders.}
To see what happens when an object temporarily disappears from view, we place two fixed gray squares ($56{\times}56$ pixels) over the four-disc Balls2D bounce arena: one in the center, where discs pass straight underneath, and one against the right wall, where discs bounce while hidden. Across 100 test clips, discs are fully hidden in 6.4\% of all steps (224 occlusion events, lasting 4 steps at the median). All models are trained for 60 epochs across two or three seeds without ever receiving occlusion labels.

\begin{figure}[!htbp]
  \centering
  \includegraphics[width=\linewidth]{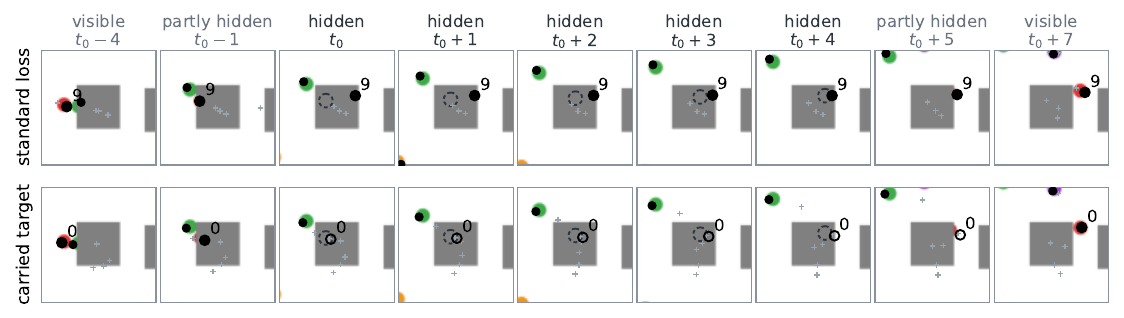}
  \caption{\textbf{A disc passing under the central occluder} (Balls2D with four discs, test clip 68, seed 11, epoch 10; cropped around the occluder, with $t_0$ marking the first fully occluded frame). Black dots mark the slot bound to each disc (labeled with the hidden disc's slot index), gray crosses mark the other slots, and the dashed circle shows the true hidden disc position. \textbf{Top (standard loss, per-frame encoding):} the slot detaches while hidden and re-binds when the disc emerges. \textbf{Bottom (carried target with hinge):} the tracker uses our predictor when the label-free gate rejects the encoding; hollow markers show carried predictions. To avoid cherry-picking, we select this clip automatically among all 39 central occlusions that last at least four frames and have the disc fully visible right before and after, picking the one whose tracking error is closest to the median (10 pixels).}
  \label{fig:occ_film}
\end{figure}

\paragraph{Identity survives occlusion, but the raw encoder detaches while hidden.}
Under the standard training loss, once a disc goes behind an occluder, its assigned slot lets go and usually parks on the gray square itself (\cref{fig:occ_film}, top). At the same time, the slot's heatmap peak drops sharply. Flagging frames where this peak falls below half of its normal median detects hidden discs without any labels. Because every frame is encoded independently, the slot snaps right back onto the correct disc within two steps in 94\% to 96\% of events as soon as the disc reappears.

However, this raw behavior creates two problems when tracking through occlusion. First, because the predictor is trained to match the raw encoder, it learns to predict that the slot will stop at the occluder rather than continue moving underneath. If we build a tracker that trusts the encoder when confident and falls back on the predictor when hidden, the standard predictor fails to follow hidden discs (\cref{tab:occ_track}, first two columns). Second, longer training blurs the confidence drop: by epoch 60, hidden slots still produce moderately high peaks, lowering detection AUC to 0.62 and 0.69.

\paragraph{Teaching the predictor to carry hidden discs.}
To stop the predictor from copying encoder detachment, we build a \emph{carried target} during training. We run the confidence gate over each training clip: whenever a slot is confident, we keep the encoder's output; whenever it is rejected, we substitute the predictor's own one-step guess (with gradients stopped). We then use this cleaner trajectory in three ways: as the history input to the predictor, as the target the predictor must match on hidden steps, and as a target that keeps the encoder's hidden slots near the guessed path.

Trained on 12-frame clips so that full occlusion events fit inside one window, the model keeps a clean confidence signal through epoch 60 ($\text{AUC} \ge 0.99$) and roughly halves open-loop rollout error on hidden steps. Paired with the confidence gate at test time, this learned predictor beats a constant-velocity rule under the central occluder at epoch 10 and approaches a hand-coded physics rule with wall reflection at the right wall (\cref{tab:occ_track}). Simply ignoring hidden steps in the prediction loss does not work: without a target holding them in place, the encoder's hidden slots drift freely.

\paragraph{Keeping the confidence gate reliable over long training.}
If we train the predictor only on visible steps while keeping the carried history and encoder anchor (\cref{tab:occ_track}, last two columns), tracking works well at epoch 10, but hidden error grows with training in every seed and the encoder gradually assigns high heatmap peaks even to hidden discs. We test two ways to stop this drift:
\begin{itemize}
  \item \textbf{Hinge loss:} adding a penalty that pushes rejected heatmap peaks below half the gate threshold keeps gate rejection at 99\% to 100\% through epoch 60, and the carried prediction stays locked onto the hidden disc (\cref{fig:occ_film}, bottom). However, pushing peaks down also makes re-binding harder: in seed 11, re-binding within two steps drops to roughly half after epoch 10, and one disc is lost by epoch 60.
  \item \textbf{Freezing:} freezing the encoder and gate thresholds after epoch 10 while continuing to train the predictor preserves the epoch-10 gate quality, which works well in one seed and less reliably in the other two.
\end{itemize}

\begin{table}[!htbp]
\centering
\resizebox{\linewidth}{!}{%
\begin{tabular}{@{}llccc@{}}
\toprule
\textbf{hidden-frame error (px), center / wall} & & \textbf{standard loss (6-frame)} & \textbf{carried target (12-frame)} & \textbf{carried, no hidden pred.\ loss} \\
\midrule
learned predictor as prior & ep.\ 10 & 25.3 / 56.4 & \textbf{10.4} / 24.9 & \textbf{9.0} / 14.7 \\
constant velocity & ep.\ 10 & 14.9 / 16.2 & 15.8 / 17.5 & 13.9 / 14.3 \\
constant velocity + wall reflection & ep.\ 10 & 14.9 / \textbf{14.7} & 15.8 / \textbf{15.9} & 13.9 / \textbf{12.8} \\
\midrule
learned predictor as prior & ep.\ 60 & 69.7 / 80.7 & 21.3 / 33.0 & 27.1 / 30.3 \\
constant velocity & ep.\ 60 & 37.5 / 43.8 & 18.4 / 23.5 & 16.5 / 21.0 \\
constant velocity + wall reflection & ep.\ 60 & 37.1 / 38.5 & 18.4 / 19.7 & 16.5 / 18.2 \\
\midrule
discs bound / confidence AUC / re-binding in 2 steps & ep.\ 60 & 4.0 / 0.66 / 95\% & 3.5 / 1.00 / 85\% & 4.0 / 0.86 / 98\% \\
\bottomrule
\end{tabular}}
\caption{\textbf{Tracking discs through occlusion on Balls2D} with the encoder in the loop (mean). Every dynamics prior uses the same label-free gate (rejecting an encoding when the slot's heatmap peak falls below half its median), and analytical trackers take each model's own accepted encodings as observations. Visible-frame error remains 3 to 6 pixels across all rows. Last column: carried target without predictor loss on hidden targets.}
\label{tab:occ_track}
\end{table}

\paragraph{Tracking occluded discs under active pushing.}
In free-bouncing motion, a disc moves on its own inertia, so simple geometric rules already predict its path well. We next test a harder case where an occluded disc moves only because the visible blue agent pushes it: Balls2D push with two target discs, the agent disc, and the same two occluders. To isolate active pushes behind occluders, we evaluate only on hidden frames where a previously seen disc has moved more than 10 pixels since disappearing.

As shown in \cref{tab:occ_push}, our predictor trained with the hinge loss tracks these hidden pushes far better than constant-velocity extrapolation, holding the last visible position, or LeWM. Because the target disc is invisible, heuristics based only on the target's past motion cannot tell when it is pushed; our relational predictor infers the push from the visible agent's motion. By contrast, freezing the encoder at epoch 10 works only in one seed; in the other two seeds, the epoch-10 encoder already assigns high peaks to hidden discs, so its gate fails to reject occluded frames and misleads every tracker.
\begin{table}[!htbp]
\centering
\begin{tabular}{@{}llcccccc@{}}
\toprule
& & \multicolumn{3}{c}{\textbf{hinge on hidden peaks}} & \multicolumn{3}{c}{\textbf{encoder frozen at ep.\ 10}} \\
\cmidrule(lr){3-5}\cmidrule(lr){6-8}
& & s11 & s12 & s13 & s11 & s12 & s13 \\
\midrule
learned prior & ep.\ 10 & \textbf{20.0} & \textbf{18.4} & \textbf{19.7} & \textbf{44.4} & 47.5 & \textbf{19.9} \\
constant velocity & ep.\ 10 & 32.3 & 29.0 & 27.1 & 45.8 & 50.6 & 24.7 \\
hold last position & ep.\ 10 & 36.7 & 35.2 & 35.1 & 46.2 & \textbf{46.1} & 31.4 \\
LeWM, one step & ep.\ 60 & 47.2 & 46.1 & 42.9 & 47.5 & 46.7 & 44.8 \\
\midrule
learned prior & ep.\ 60 & \textbf{29.0} & \textbf{22.9} & \textbf{25.9} & \textbf{44.9} & \textbf{45.9} & \textbf{24.5} \\
constant velocity & ep.\ 60 & 32.0 & 28.1 & 27.7 & 45.8 & 50.6 & 24.7 \\
\bottomrule
\end{tabular}
\caption{\textbf{Tracking discs pushed while hidden} (Balls2D push with occluders, 400 test clips): median position error (pixels) across the 455 hidden frames per seed where a disc moves more than 10 pixels since its last visible frame. All priors use the same label-free gate on each model's own encodings. LeWM (60 epochs, same seed) predicts one step from three observed frames and is read out via an MLP probe trained on ground-truth positions on the same frames (refitted per comparison, accounting for slight differences across halves); this probe already errs by 22 to 25 pixels on visible frames, compared to 4 to 7 pixels for our encoder.}
\label{tab:occ_push}
\end{table}

\paragraph{Closed-loop planning under occlusion.}
Finally, we test planning on push episodes where every disc is visible at the start and goal frames, but at least one disc becomes fully hidden along the way (\emph{hidden}, or \emph{hidden 4+} when hidden for at least four steps). Because these tasks require roughly twice as much pushing as random clips (median displacement 81 vs.\ 40 pixels), we compare against a \emph{matched control} set of occlusion-free tasks with the same displacement distribution. The planner replans every two steps so that hidden states frequently occur at replanning boundaries.

Under occlusion (\cref{tab:occ_plan}), both \ours variants roughly double LeWM's success rate and outperform Delta-JEPA, though occlusion still lowers success by about 40\% relative to the occlusion-free control. C-JEPA loses only a few points under occlusion because its recurrent video encoder carries slots across frames and its predictor is trained to fill in masked objects, matching \ours under occlusion while trailing far behind on the visible control. Two practical limits bound performance here: at replanning steps, the hinge variant's carried state still places a fully hidden disc 37 to 38 pixels from its true location (versus a 16-pixel success tolerance), and in roughly half to two-thirds of the tasks the agent disc itself is hidden in the goal image.

\begin{table}[!htbp]
\centering
\begin{tabular}{@{}lccc@{}}
\toprule
& \textbf{matched control} & \textbf{hidden} & \textbf{hidden 4+} \\
\midrule
LeWM & 22.2 {\scriptsize(20.0--24.5)} & 12.2 {\scriptsize(9.5--14.5)} & 14.2 {\scriptsize(11.5--15.5)} \\
Delta-JEPA & 21.2 {\scriptsize(16.0--25.0)} & 17.5 {\scriptsize(15.0--22.0)} & 20.5 {\scriptsize(16.5--24.5)} \\
C-JEPA$^\ast$ & 29.2 {\scriptsize(27.5--31.0)} & 27.0 {\scriptsize(25.5--29.0)} & \textbf{25.5} {\scriptsize(23.0--28.0)} \\
\ours, hinge & 41.7 {\scriptsize(33.5--46.5)} & 25.7 {\scriptsize(22.5--27.5)} & 21.5 {\scriptsize(19.0--24.5)} \\
\ours, frozen & \textbf{47.0} {\scriptsize(39.5--52.5)} & \textbf{29.3} {\scriptsize(22.0--35.0)} & 25.0 {\scriptsize(21.5--28.5)} \\
\bottomrule
\end{tabular}
\caption{\textbf{Closed-loop planning under occlusion} (Balls2D push with two discs and two occluders, 60-epoch models, replanning every two steps): success rate (\%), reporting mean (range) over three seeds across 200 tasks per seed. \emph{Hidden}: a disc is fully occluded between visible start and goal frames; \emph{hidden 4+}: occluded for at least four consecutive steps; \emph{matched control}: occlusion-free windows matched to the same disc displacement distribution. All models are trained on the same occluded push dataset, with baselines following \cref{app:baselines} (C-JEPA allocated one extra slot per occluder). Paired sign tests pooled across seeds and both occluded splits confirm \ours outperforms LeWM with $p{=}1.5{\times}10^{-11}$ (hinge) and $p{=}1.2{\times}10^{-18}$ (frozen), outperforms Delta-JEPA with $p{=}0.0055$ and $p{=}1.2{\times}10^{-6}$, and matches C-JEPA ($p{=}0.13$ and $0.62$). $^\ast$Frozen pretrained DINOv2 features.}
\label{tab:occ_plan}
\end{table}

\subsection{Comparison with Particle World Models}
\label{app:particle}

Particle world models~\citep{daniel2023ddlp,daniel2026latent} learn keypoint particles by reconstructing pixels. To test whether their particle indices follow moving objects over time, we train LPWM~\citep{daniel2026latent} using its official code and Balls configuration on the four-disc free-motion dataset of \cref{app:balls2d}. We use the same 500 training and 60 test episodes, keeping every second frame (32 frames per episode) and resizing images to the $64{\times}64$ resolution expected by that configuration. Aside from updating the data path, episode length, and animation length, we keep all default settings, train for the configured 150 epochs, and evaluate the final checkpoint.

When processing multi-frame clips, LPWM keeps all 64 particles in its encoder, with one particle anchored to each $8{\times}8$ spatial grid patch, and filters them only inside the decoder. As a result, particle $i$ always belongs to grid patch $i$. Because LPWM's encoder applies temporal attention across its input window, we split each 32-frame test episode into two 21-frame windows matching its training length (frames 0 to 20 and 11 to 31) and score them as separate clips. \ours encodes every frame on its own and is evaluated on the exact same windows (three seeds, ten-epoch models from \cref{sec:balls}).

In LPWM, each particle coordinate marks the center of a local glimpse rather than the center of the disc itself, and its decoder draws the disc at a fixed shift from that glimpse center. Across all test frames, visible particles sit at a constant offset of $(35.1, 2.9)$ pixels (scaled to our 224-pixel frame) from the true disc centers. Subtracting this single global offset before measuring distance puts visible particles within 1.2 pixels of the true disc centers (median), whereas the $R^2$ scores fit an affine map and do not depend on any constant shift.

\begin{figure}[!htbp]
\centering
\includegraphics[width=\linewidth]{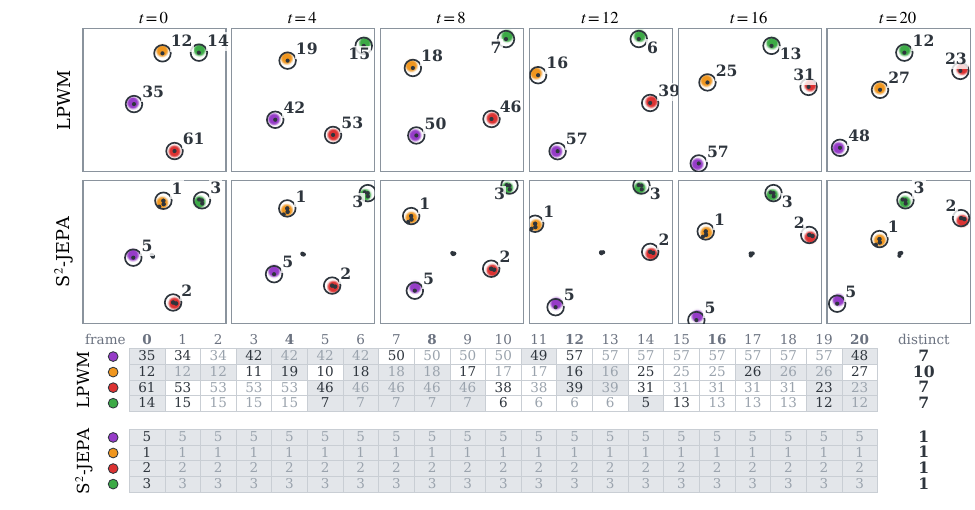}
\caption{\textbf{The index on each disc over one test window.} Four bouncing discs in one of the 21-frame windows of \cref{tab:lpwm}. \emph{Top:} every fourth frame; dots mark all visible LPWM particles (positions corrected by the constant offset) and all slots of \ours, and each disc is circled and labeled with the index on it, the nearest visible particle for LPWM and the slot that the identity score assigns to the disc for \ours. \emph{Bottom:} the index on each disc in every frame; the shading alternates whenever the index changes, and the last column counts the distinct indices. LPWM passes each disc from particle to particle as it moves, while one slot of \ours stays on each disc for the whole window.}
\label{fig:lpwm_index}
\end{figure}

\Cref{tab:lpwm} summarizes the results. Because LPWM's decoder must redraw each disc in pixel space, it locates discs even more tightly than \ours (1.2 pixels vs.\ 2.6 to 3.9 pixels for our matched slots). However, LPWM has no persistent index that stays with a moving disc (\cref{fig:lpwm_index}): as a disc crosses patch boundaries, it is handed off from one grid particle to another, so a single index stays on a disc for only a fraction of a 21-frame window, and for even less when the disc travels farther. A synthetic patch-anchored oracle shows the exact same drop-off. By contrast, \ours keeps one slot index locked onto each disc across the entire window in every seed, no matter how far the disc moves.

This experiment tests one specific property required by our index-matched planning cost: a fixed slot index that follows each entity over time. LPWM does not aim to provide persistent indices, since its patch-anchored particles are designed for policies or set-matching costs. In addition, LPWM runs at $64{\times}64$ resolution rather than $224{\times}224$, and we do not compare planning here. Isolating the effect of pixel reconstruction from our self-supervised objective would require training our own keypoint encoder with a reconstruction loss in place of Stacked SIGReg while keeping the same predictor and planner, which we leave outside this comparison.

\begin{table}[!htbp]
\centering
\begin{tabular}{@{}lcccc@{}}
\toprule
& \textbf{fixed-index $R^2$} & \textbf{matched $R^2$} & \textbf{coverage} & \textbf{coverage by displacement} \\
\midrule
\ours (3 seeds) & \textbf{1.00} & 1.00 & \textbf{1.00} & \textbf{1.00} / \textbf{1.00} / \textbf{1.00} \\
LPWM & 0.04 to 0.09 & 1.00 & 0.35 & 0.42 / 0.34 / 0.28 \\
patch-anchored oracle & 0.01 & 1.00 & 0.22 & 0.26 / 0.23 / 0.19 \\
\bottomrule
\end{tabular}
\caption{\textbf{Does an index follow a disc?} Four bouncing discs across 60 test episodes (120 windows of 21 frames). \emph{Fixed-index $R^2$}: highest affine-fit $R^2$ from each disc's true trajectory to any single index over all frames (the identity score of \cref{sec:identity}; range across the four discs for LPWM). \emph{Matched $R^2$}: the same fit after assigning discs to distinct indices per frame via Hungarian matching on distance, measuring localization without persistent identity. \emph{Coverage}: largest fraction of frames within a window during which a single index stays within 16 pixels of a disc, averaged across discs and windows, and broken down by tertiles of disc displacement within the window (47 to 113, 113 to 148, and 149 to 240 pixels). The oracle places the particle of each occupied patch directly on the disc and leaves unoccupied particles at their patch centers.}
\label{tab:lpwm}
\end{table}
\subsection{Real Video and BridgeData V2}
\label{app:real}

\begin{figure}[!htbp]
  \centering
  \includegraphics[width=\linewidth]{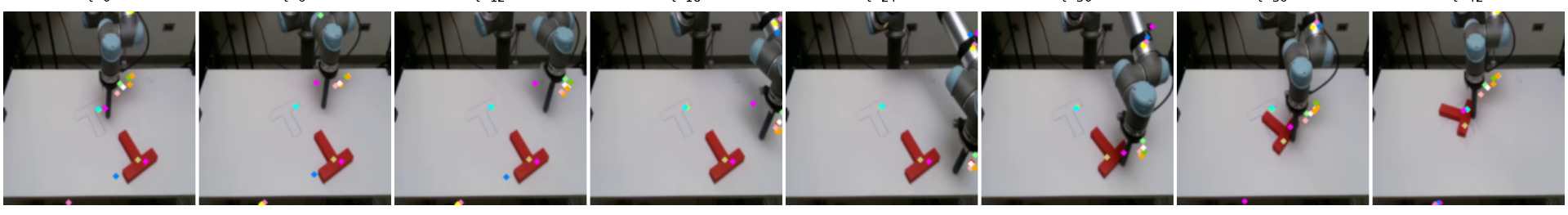}\\[2pt]
  \includegraphics[width=\linewidth]{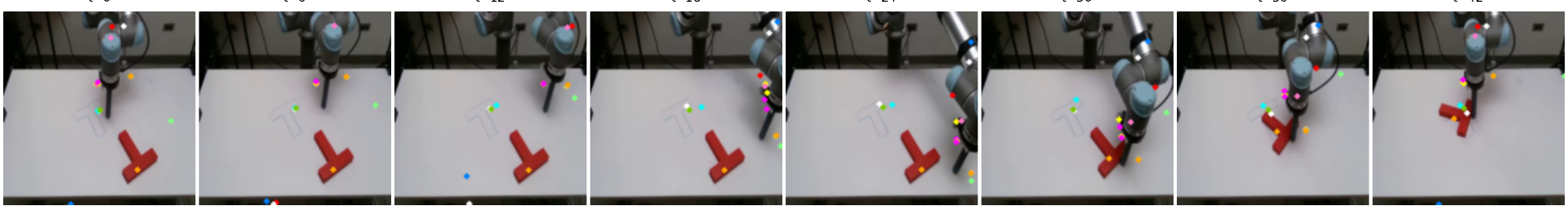}\\[2pt]
  \includegraphics[width=\linewidth]{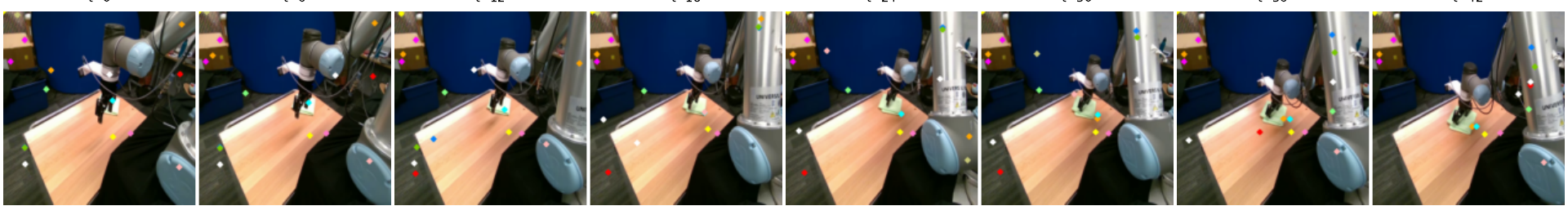}
  \caption{\textbf{Real-video rollouts for the remaining seeds} Rows show real PushT and Berkeley UR5, sampled every sixth frame. Every frame is encoded independently, with dots colored by slot index. Slots track the end-effector and the manipulated object, while the remaining slots stay on static background structures.}
  \label{fig:real_more}
\end{figure}

\Cref{fig:real_more} shows qualitative rollouts for the remaining seeds on the real-video datasets of \cref{app:env}, complementing \cref{fig:real}; every frame is encoded independently. Across all seeds, slots naturally split into dynamic trackers and static anchors:
\begin{itemize}
  \item \textbf{Real PushT ($N{=}16$, 30 epochs):} Several slots ride on the end-effector as it moves across the table, one or two slots stay locked onto the T-block as it is pushed, and the remaining slots anchor onto static landmarks such as the goal outline.
  \item \textbf{Berkeley UR5 ($N{=}16$, 40 epochs, single scene):} A few slots track the robot gripper and the object it carries, while the rest settle along the image border and static background features.
\end{itemize}

\begin{figure}[!htbp]
  \centering
  \includegraphics[width=\linewidth]{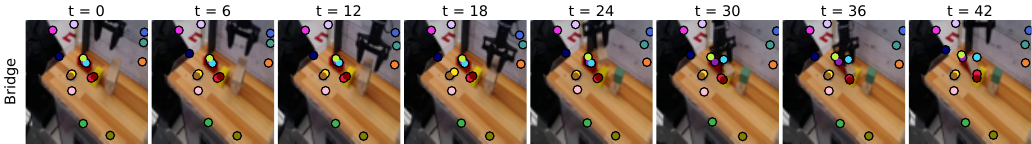}
  \caption{\textbf{Failure mode on BridgeData V2} (5000 episodes across many kitchens, $N{=}16$, dot-product heatmap head; sampled every sixth frame, colored by slot index). The gripper moves and grasps while all slots stay fixed on a static lattice; all four trained variants exhibit the same behavior.}
  \label{fig:bridge}
\end{figure}

On BridgeData V2, which spans many different kitchens, this behavior breaks down (\cref{fig:bridge}): the robot gripper moves and grasps objects while every slot remains frozen in place. We tested four variants (the base recipe, frame skip 4, a motion-weighted prediction loss, and a wider position prior ($\sigma_p{=}0.35$)) and all four park the slots on a static spatial lattice. This failure follows directly from how Stacked SIGReg works (\cref{sec:objective}): because it measures coordinate variance across the batch, a training batch that mixes thousands of distinct scenes already supplies rich scene-to-scene layout variation, allowing slots to satisfy the variance target without tracking motion. In a single fixed scene, by contrast, the only way a slot can achieve batch variance is to follow a moving entity.

\subsection{Sensitivity}
\label{app:sensitivity}

\Cref{tab:sensitivity} varies the hyperparameters of Stacked SIGReg on PushT one at a time around our default setting ($\lambda_p{=}\lambda_f{=}0.2$, $\sigma_p{=}0.55$): scaling $\lambda_p$ by $4{\times}$ in either direction, scaling $\sigma_p$ by $2{\times}$, and setting $\lambda_f{=}0$. Each variant is trained with seeds 11 and 12 under the main training recipe; the final row removes the spatial bias maps $B_n$. We evaluate closed-loop planning on the 500 paired episodes of \cref{tab:bench} and compute the single-slot identity score as in \cref{sec:identity}. To test whether the slot positions as a whole still capture entity locations even when an entity is shared across multiple slots, we also fit a linear ridge probe from all 32 slot coordinates of a frame to the center coordinates of the agent and the T-block (trained on 480 clips and evaluated by held-out $R^2$ on 120 clips). Because the agent stays close to the block in expert demonstrations, the block's true pose alone predicts the agent's position with $R^2{=}0.54$, which serves as a chance baseline for agent recovery.

\paragraph{Hyperparameter effects and the geometric role of $\sigma_p$.}
The position regularization weight $\lambda_p$ requires a minimum floor: reducing it to a quarter of the default ($\lambda_p{=}0.05$) causes planning to fail in both seeds, whereas increasing it fourfold ($\lambda_p{=}0.8$) maintains near-default performance. Setting $\lambda_f{=}0$ leaves planning success intact: without feature regularization, the variance of the raw glimpse features shrinks by three orders of magnitude, but the default planning cost reads slot positions only, and those positions continue to encode both the agent and the block. Removing the bias maps $B_n$ likewise keeps success and identity at the default level. Note also that Stacked SIGReg projects the stacked coordinates or features onto 1024 random 1-D directions and tests each projection across the 64 clips of a batch per frame; because each test is univariate, it does not require batch sizes larger than the feature dimension.

The spatial scale $\sigma_p$ is the most sensitive parameter: halving or doubling it causes one of the two seeds to fail. This sensitivity has a clear geometric cause. Because Stacked SIGReg regularizes $P/\sigma_p$ toward a unit normal distribution, $\sigma_p$ directly sets the target spatial spread of keypoints inside the normalized $[-1, 1]^2$ image frame. Setting $\sigma_p$ too small ($\sigma_p{=}0.275$) pulls keypoints toward the image center, whereas setting it too large ($\sigma_p{=}1.1$) pushes them toward the image borders. Crucially, because all visual environments share the same $[-1, 1]^2$ coordinate frame, $\sigma_p{=}0.55$ (roughly one quarter of the image width) reflects the geometry of normalized image coordinates. Therefore, it is not a task-specific property, and can be transfered directly to all benchmark tasks, Balls2D, and real videos without tuning (\cref{app:para}).

\paragraph{What drives index-matched planning.}
Comparing the last two column groups of \cref{tab:sensitivity} clarifies what the planner relies on. Every run that fails at planning fails to represent the agent in its slot positions: the multi-slot position probe recovers the agent with $R^2 \in [0.56, 0.58]$, no better than guessing from the block's pose alone. Conversely, every run that plans well encodes both the agent and the block cleanly across its slot positions ($R^2 \ge 0.74$). Notably, high planning success does not require a single slot to sit directly on an entity's geometric center (for example, at $\lambda_p{=}0.8$, single-slot center $R^2$ is moderate while multi-slot position $R^2$ and planning success remain high). When multiple slots attach to distinct parts or edges of an object, such as different ends of a rotating T-block, no single slot varies purely linearly with the object's center, yet the joint constellation of slots captures the full pose. What index-matched planning fundamentally requires is that each slot index $n$ stays consistently bound to the same entity or object part across frames and in the goal image, which is why shuffling goal slot indices destroys planning even when entities are represented jointly across slots (\cref{tab:ablation}).

\begin{table}[!htbp]
\centering\small
\begin{tabular}{@{}lcccccc@{}}
\toprule
& \multicolumn{2}{c}{\textbf{success (\%)}} & \multicolumn{2}{c}{\textbf{identity agent / block}} & \multicolumn{2}{c}{\textbf{positions $\to$ agent / block}} \\
\midrule
\multirow{2}{*}{default ($\lambda_p{=}\lambda_f{=}0.2$, $\sigma_p{=}0.55$)}
  & \multicolumn{2}{c}{\textit{mean:} 83.9} & \multicolumn{2}{c}{\textit{mean:} 0.89 / 0.86} & \multicolumn{2}{c}{\textit{mean:} 0.94 / 0.96} \\
  & \multicolumn{2}{c}{\textit{median:} 85.6} & \multicolumn{2}{c}{\textit{median:} 0.99 / 0.90} & \multicolumn{2}{c}{\textit{median:} 0.99 / 0.96} \\
\midrule
& \textbf{seed 11} & \textbf{seed 12} & \textbf{seed 11} & \textbf{seed 12} & \textbf{seed 11} & \textbf{seed 12} \\
\cmidrule(lr){2-3}\cmidrule(lr){4-5}\cmidrule(lr){6-7}
$\lambda_p{=}0.05$ & 22.8 & 25.4 & 0.50 / 0.80 & 0.50 / 0.91 & 0.57 / 0.89 & 0.58 / 0.96 \\
$\lambda_p{=}0.8$ & 77.8 & 80.6 & 0.58 / 0.41 & 0.42 / 0.27 & 0.91 / 0.82 & 0.86 / 0.81 \\
$\lambda_f{=}0$ & 81.6 & 85.4 & 0.95 / 0.39 & 0.95 / 0.39 & 0.99 / 0.88 & 0.99 / 0.86 \\
$\sigma_p{=}0.275$ & 20.2 & 74.8 & 0.45 / 0.90 & 0.71 / 0.91 & 0.56 / 0.97 & 0.89 / 0.95 \\
$\sigma_p{=}1.1$ & 80.2 & 18.0 & 0.98 / 0.53 & 0.40 / 0.56 & 0.99 / 0.88 & 0.57 / 0.89 \\
$B_n$ removed & 80.6 & 85.0 & 0.99 / 0.65 & 0.99 / 0.90 & 1.00 / 0.92 & 1.00 / 0.95 \\
\bottomrule
\end{tabular}
\caption{\textbf{Sensitivity of the recipe on PushT}: planning success (500 paired episodes), identity score (best-slot $R^2$ among slots that move at least half as far as the entity), and held-out $R^2$ of a linear probe from all slot positions to the agent's and the block's position. The top two rows report the mean and median of the default configuration across five seeds; the remaining rows report individual runs on seeds 11 and 12. The block's pose alone predicts the agent's position with $R^2{=}0.54$.}
\label{tab:sensitivity}
\end{table}

\subsection{Full Ablation Table, Identity, and Representation Analyses}
\label{app:analyses}

\paragraph{Full ablation table.}
\Cref{tab:ablation_full} expands \cref{tab:ablation} by evaluating every ablation arm under four inference-time planning costs, alongside its identity score and number of frozen slots. Two patterns stand out:
\begin{itemize}
  \item \textbf{Broken representations cannot be rescued at test time:} The pooled-SIGReg, unregularized, and Chamfer-loss models stay below 19\% success under every cost—even when the pooled-SIGReg model is planned with an order-free Chamfer cost.
  \item \textbf{Slot attention stores identity in features rather than coordinates:} Replacing our keypoint head with slot attention yields low coordinate identity ($0.24 / 0.13$) because its slots do not track object positions in 2-D space, yet it plans well once the feature cost term is added ($83.0\%$), showing that entity identity lives in its feature vectors.
\end{itemize}

\begin{table}[!htbp]
\centering
\resizebox{\linewidth}{!}{%
\begin{tabular}{@{}lccccccc@{}}
\toprule
\textbf{PushT, $N{=}16$} & \textbf{seeds} & \textbf{slot cost} & \textbf{+feat.} & \textbf{+feat., perm.\ feats} & \textbf{Chamfer (+0.1 feat.)} & \textbf{agent / block} & \textbf{static slots} \\
\midrule
full recipe & 3 & 82.6$\pm$5.6 & 85.3$\pm$3.3 & 66.9$\pm$8.8 & 69.9$\pm$7.1 & 0.99 / 0.87 & 0.0 \\
SIGReg $\to$ pooled & 3 & 13.3$\pm$4.9 & 18.1$\pm$4.8 & 6.0$\pm$2.4 & 17.1$\pm$3.2 & 0.51 / 0.85 & 1.3 \\
SIGReg $\to$ none & 3 & 3.2$\pm$0.7 & 3.7$\pm$2.4 & 3.7$\pm$2.3 & 3.5$\pm$1.9 & -- / -- & 16.0 \\
prediction loss $\to$ Chamfer & 3 & 7.2$\pm$2.7 & 7.1$\pm$1.7 & 6.1$\pm$1.7 & 8.9$\pm$4.7 & 0.47 / 0.37 & 0.0 \\
predictor $\to$ MLP (no cross-slot attention) & 3 & 48.4$\pm$3.3 & 54.9$\pm$3.8 & 43.6$\pm$2.6 & 41.1$\pm$5.2 & 1.00 / 0.62 & 0.0 \\
bias maps $B_n$ $\to$ none & 3 & 83.9$\pm$2.9 & -- & -- & -- & 0.99 / 0.88 & 0.0 \\
encoder $\to$ slot attention & 3 & 72.7$\pm$8.2 & 83.0$\pm$5.1 & 71.0$\pm$7.6 & 61.9$\pm$7.0 & 0.24 / 0.13 & 0.7 \\
latent $\to$ one pooled vector & 3 & 55.9 & -- & -- & -- & -- & -- \\
LeWM, retrained & 3 & 92.0$\pm$0.2 & -- & -- & -- & -- & -- \\
LeWM shrunk to 3.8M & 3 & 24.5$\pm$5.5 & -- & -- & -- & -- & -- \\
\bottomrule
\end{tabular}}
\caption{\textbf{Ablations on PushT}, 500 paired episodes per seed, mean$\pm$s.d.\ over seeds, under four inference-time costs (slot-matched positions; with features at weight 1; with the goal's features permuted; Chamfer with a 0.1 feature term). Identity: median over three seeds of the best-slot $R^2$, the same seeds as the success rates (--: no slot moves); static slots: mean number of slots that never move. The slot-attention arm was trained without predictor dropout.}
\label{tab:ablation_full}
\end{table}

\paragraph{Identity score.}
To score entity tracking on an object with ground-truth coordinates, we encode 60 clips of 12 frames each (sampled every fifth frame, 720 frames total). For every slot, we fit an affine map by least squares from the entity's ground-truth coordinates to the slot's 2-D image trajectory and take the highest $R^2$ across slots. Because affine $R^2$ is scale-invariant, a nearly stationary slot with tiny correlated jitter could otherwise achieve a high score; we therefore restrict candidates to slots whose root-mean-square displacement is at least half that of the entity in image space (using the camera scale of $224/512$ pixels per unit on PushT). On Cube, the entity coordinates are 3-D and the affine map approximates the camera projection; on real videos, we apply the exact same fit to the proprioceptive end-effector coordinates.

\paragraph{Probes.}
For the linear probes in \cref{fig:analysis_1}, we train ridge regressions on 1000 PushT clips to predict ground-truth physical quantities from slot positions, glimpse features, or both (choosing the regularization strength by episode-level cross-validation, with standardized targets and held-out $R^2$). Both readout inputs receive two consecutive frames: either the slot positions and their frame-to-frame differences, or the glimpse features and their differences. Contact is defined geometrically as the agent disc lying within two units of the T-block outline (49\% of frames) and is evaluated via the balanced accuracy of a class-balanced logistic probe.

Block orientation is weak in the position readout because slots on the T-block cluster near its symmetry axis (within 4 to 12 pixels of the center of mass on a 57-pixel T-block); thus, their coordinates pin down the block's location tightly while capturing rotation only through small off-center shifts. Even so, this orientation signal is genuine: a probe given the true center coordinates of the agent and the block—which carry zero orientation information—achieves only $R^2 \approx 0$.

\paragraph{Stacked SIGReg and the effective rank.}
A natural reading of \cref{eq:stacked} is that pushing stacked slot positions toward an isotropic Gaussian would force all slots to move independently. In practice, trained models do not decorrelate slots (\cref{tab:erank}): the 32 position coordinates of the full recipe have an effective rank of 8 to 14 across frames, compared to roughly 4 for pooled SIGReg, 1 to 2 without SIGReg (where nearly all slots freeze), and 5 physical degrees of freedom for the agent and block.

The effective rank stays well below 32 because multiple slots attach to the same rigid body and move together. At the same time, the rank above 5 is not caused by small background jitter: weighting each coordinate by its variance (covariance rank) does not lower the rank, and restricting to the eight most active slots alone still yields a rank of 8 to 12. Rather than forcing full independence, stacking simply rules out degenerate joint distributions, such as all slots freezing or collapsing onto one point, and leaves the prediction loss to decide which moving entities the slots track (\cref{sec:objective}).

\begin{table}[!htbp]
\centering
\resizebox{\linewidth}{!}{%
\begin{tabular}{@{}lcccccc@{}}
\toprule
\textbf{arm, seed} & \textbf{rank (corr.)} & \textbf{rank (cov.)} & \textbf{rank, 8 most-moving} & \textbf{coordinates} & \textbf{frozen} & \textbf{mean $|$corr$|$} \\
\midrule
full recipe, 11 / 12 / 13 & 11.4 / 8.0 / 14.4 & 11.7 / 9.6 / 15.4 & 8.0 / 9.2 / 11.8 & 32 & 0 & 0.21 / 0.28 / 0.17 \\
SIGReg $\to$ pooled, 11 / 12 / 13 & 4.4 / 4.0 / 4.1 & 4.6 / 3.0 / 2.8 & 4.2 / 3.6 / 3.6 & 32 & 0 & 0.47 / 0.51 / 0.47 \\
SIGReg $\to$ none, 11 / 12 / 13 & 1.7 / -- / 2.0 & 1.7 / -- / 2.0 & 1.0 / -- / 1.0 & 2 / 0 / 2 & 30 / 32 / 30 & 0.63 / -- / -- \\
pred.\ loss $\to$ Chamfer, 11 / 12 / 13 & 15.8 / 13.7 / 10.6 & 15.5 / 13.5 / 9.4 & 9.1 / 8.4 / 7.0 & 32 & 0 & 0.12 / 0.19 / 0.29 \\
\bottomrule
\end{tabular}}
\caption{\textbf{Covariance of the stacked slot positions across frames} (PushT, 60 clips): exponential of the spectral entropy of the correlation matrix after removing frozen coordinates, and the mean absolute correlation between coordinates of different slots. The covariance-based rank weights each coordinate by its variance; the third column restricts the correlation rank to the eight slots with the largest position variance.}
\label{tab:erank}
\end{table}

\end{document}